\documentclass{article} 
\usepackage{iclr2027_conference,times}

\usepackage{amsmath,amsfonts,bm}

\def\eqref#1{equation~\ref{#1}}

\def\1{\bm{1}}

\DeclareMathAlphabet{\mathsfit}{\encodingdefault}{\sfdefault}{m}{sl}
\SetMathAlphabet{\mathsfit}{bold}{\encodingdefault}{\sfdefault}{bx}{n}

\usepackage{hyperref}
\usepackage{url}
\usepackage{enumitem}
\usepackage{graphicx}
\usepackage{amsmath}
\usepackage{amssymb}

\usepackage{wrapfig}
\usepackage{bbm}
\usepackage{rotating}
\usepackage{multicol}
\usepackage{multirow}
\usepackage{bm} 
\usepackage{subcaption}
\usepackage{booktabs}
\usepackage{array}

\title{Where Do Spatial Answers Come From? Tracing Utility Across the Visual Scene}

\author{Yitao Xu, Sabine Süsstrunk, Tong Zhang \\
\texttt{\{yitao.xu, sabine.susstrunk,  tong.zhang\}@epfl.ch} \\
School of Computer and Communication Sciences \\
École Polytechnique Fédérale de Lausanne \\
Lausanne, Switzerland
}

\definecolor{limegreen}{rgb}{0.2, 0.8, 0.2}
\definecolor{worsered}{HTML}{B80000}
\definecolor{venetianred}{rgb}{0.78, 0.03, 0.08}
\definecolor{princetonorange}{rgb}{1.0, 0.56, 0.0}
\definecolor{royalpurple}{rgb}{0.47, 0.32, 0.66}
\definecolor{airforceblue}{rgb}{0.36, 0.54, 0.66}
\definecolor{customorange}{HTML}{ff7f0e}
\definecolor{customblue}{HTML}{1f77b4}
\definecolor{customgold}{HTML}{ffcd3f}
\definecolor{customyellow}{HTML}{f6b600}
\definecolor{myblue}{HTML}{2353bf}
\definecolor{custombrown}{HTML}{8c564b}

\definecolor{teasergreen}{HTML}{588937}
\definecolor{teaserorange}{HTML}{D56315}

\definecolor{umapred}{HTML}{800337}
\definecolor{umapyellow}{HTML}{ffc000}
\definecolor{umapgreen}{HTML}{548235}
\definecolor{umaporange}{HTML}{f3b066}
\definecolor{umapblue}{HTML}{4B70B0}

\definecolor{toyorange}{HTML}{EE7100}
\definecolor{toyred}{HTML}{F54B2F}
\definecolor{toyblue}{HTML}{4472C4}

\def\uspace{U-Space}
\def\utilityspace{Utility Space}
\def\uprobe{U-probe}
\def\utilityprobe{Utility Probe}
\def\utility{utility}
\def\Utility{Utility}
\def\supp{Appendix}
\def\qwena{Qwen3.5}
\def\int{InternVL3.5}
\def\qwenb{Qwen3VL}
\def\glm{GLM4.1V}
\def\qwenc{Qwen2.5VL}

\newcommand{\reviclr}[1]{\textcolor{black}{#1}}

\iclrfinalcopy 
\begin{document}

\maketitle

\begin{abstract}
Vision-language models (VLMs) have made rapid progress in video-based spatial reasoning. However, it remains unclear which visual features these models rely on to generate their answers.
%
Attention maps and representation probes reveal where a model attends and what information it encodes, but do not by themselves establish which feature directions a particular answer depends on.
%
We introduce \utilityprobe{} (\uprobe{}), a training-free method that identifies an answer-conditioned feature subspace, termed \utilityspace{} (\uspace{}), by coupling visual representations with gradients of the answer. Deletion and steering interventions validate the causal role of \uspace{}, whose contributions we trace across the visual scene. The leading feature directions in \uspace{} are interpretable as spatial concepts, and the subspaces for corresponding tasks agree across datasets.
%
%
Deployed on VLMs finetuned on spatial tasks, \uprobe{} reveals that scene-level spatial reasoning is supported by not only the queried objects but also features distributed over the scene, particularly on walls and floors, i.e., \textit{\textbf{scene structure}}. During finetuning, regional \utility{} after as few as 20 steps predicts later model performance, providing an early diagnostic of spatial SFT, whereas regional attention does not. Our results connect answer-conditioned feature subspaces to their use across the scene and identify scene structure as an important substrate for spatial reasoning.

\end{abstract}

\section{Introduction}
Vision-language models (VLMs) \citep{qwen3vl,qwen25vl,glm4v,internvl35,qwen35} have become competent at spatial reasoning from images and videos, including estimating distances and sizes, counting objects, and reasoning about relative directions in complex scenes \citep{qwen3vl,mmsi,cambrian-s-vsi590k,cambrian-p,osibench,revsi}. Supervised finetuning (SFT) on spatial data \citep{cambrian-p,cambrian-s-vsi590k,spar} further improves these capabilities. \reviclr{Here, we focus on a central question:}

\begin{center}
  \begin{minipage}{0.83\linewidth} 
    \vspace{-6pt}
    \emph{What visual information does a VLM actually use to produce a spatial answer? }
  \end{minipage}
  \vspace{-6pt}
\end{center}

Answering this question requires distinguishing what a model represents from what it actually uses. We study this distinction at the level of answer-supporting feature subspaces.
A visual token may encode several properties of the same region, e.g., both appearance and geometry. Attending to that token does not reveal which property supports a spatial answer. Attention-based analyses reveal attended or influential components \citep{adaptvis-attn1,attention-in-space,gaze-heads,scale-adapter}, while feature analyses reveal what spatial information is encoded in hidden representations \citep{spatial-feature-space,why-far-looks-up,object-orientations}. \reviclr{Decodability alone does not establish whether a feature contributes to an answer. Prior interventions have demonstrated answer-level effects of selected attention heads and spatial directions \citep{attention-in-space,gaze-heads,knowing-isnt-saying,decodable-not-grounded}.
\cite{spatial-feature-bg} establish a causal role for spatial ordering information carried in background tokens. We introduce U-probe to identify answer-conditioned directions without fitting an auxiliary probe or constructing contrasting example groups, and to quantify their task-dependent contributions across semantic visual regions.}


\begin{figure}[!htbp]
    \centering
    \includegraphics[width=0.9\linewidth,trim={0 200 170 180},clip]{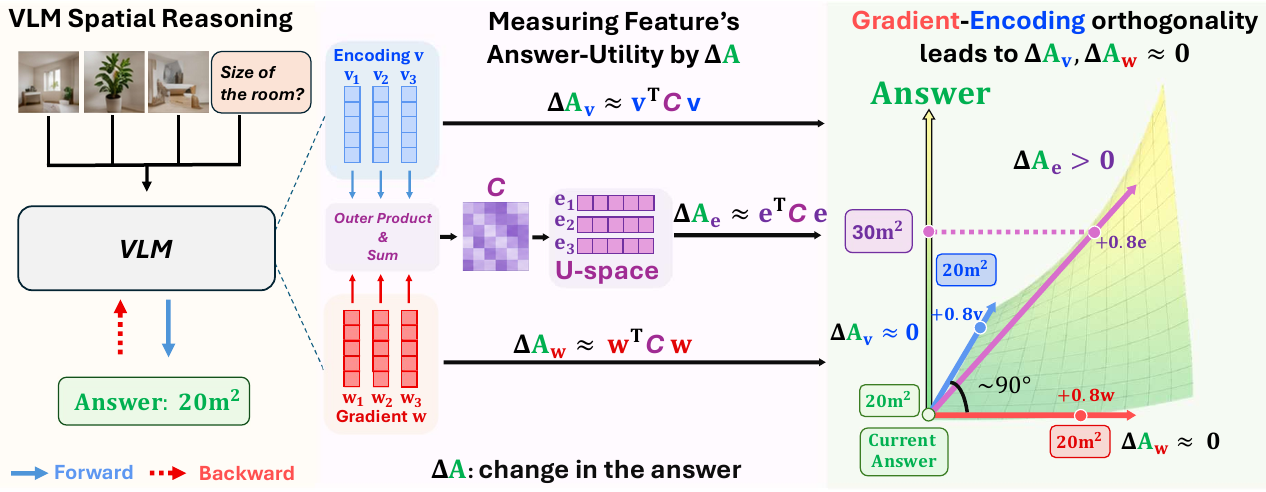}
    \caption{\textbf{What features does a VLM actually use for spatial reasoning?} \utilityprobe{} (\uprobe{}) couples encoded features and answer gradient, identifying the answer-relevant feature directions as \utilityspace{} (\uspace{}).}
    \label{fig:teaser}
    \vspace{-10pt}
\end{figure}

\uprobe{} is a training-free method for identifying \utilityspace{} (\uspace{}), a compact, answer-conditioned visual feature subspace. \uprobe{} couples token representations with gradients of the answer score, yielding directions along which represented content and answer sensitivity coincide. \reviclr{It avoids the auxiliary fitting used by supervised linear probes and DAS, as well as the contrasting example groups used by difference-in-means methods. With model-generated answers, it also requires no ground-truth answer labels. Therefore, it is training-free, label-free, and counterfactual-free.}
We validate the causal role of \uspace{} by intervention: removing \uspace{} features reduces answer confidence, and moving representations along \uspace{} feature directions systematically steers generated spatial answers. The resulting directions are interpretable as spatial concepts and show cross-dataset agreement for corresponding spatial tasks.

Having identified which feature directions support an answer, we next ask where their contributions lie in the visual scene. We quantify each token's contribution within \uspace{} as its \utility{} and trace it to semantic regions of the input. Across five VLMs on VSI590K/VSI-Bench \citep{vsibench,cambrian-s-vsi590k} and a video set constructed from SPAR-7M \citep{spar}, scene-demanding answers run on not only the queried objects but also features distributed across the scene, particularly walls and floors, which we term \verb|scene structure|. Feature interventions confirm that \verb|scene structure| regions carry causally relevant features for questions about the room and spatial relations within it, even when they are not explicitly mentioned in the question.

We also find that SFT largely redirects the use of visual content already present in the base model. During SFT, stronger models retain a larger fraction of utility magnitude on scene structure for scene-demanding questions. Using only training samples without ground-truth labels, regional utility after as few as 20 SFT steps predicts the models' final accuracy gain from the visual input on held-out evaluation, whereas the corresponding regional attention shows no significant correlation. This provides an early diagnostic of spatial finetuning.

Our results establish a connection from feature directions, to causal dependence of the answer, to semantic regions of the scene, and finally to model performance. In summary, our contributions are:
\begin{itemize}[leftmargin=*]
    \item \textbf{\uprobe{} and \uspace{}:} an answer-conditioned analysis yielding interpretable, causally validated feature directions that agree across datasets for corresponding spatial tasks.
    \reviclr{\item{\textbf{Quantifying scene structure’s role in spatial answers:}} We distinguish scene structure, i.e., wall and floor regions, from queried objects and other regions, quantify their task-dependent utility, and validate scene structure contributions to the VLM answers through regional feature deletion.}
    \item \textbf{An early diagnostic of spatial SFT:} regional \utility{} predicts final vision margins across models from as few as 20 SFT steps.
\end{itemize}

\vspace{-5pt}
\section{Related work}
\label{sec:related-word}
\vspace{-5pt}
\textbf{Spatial reasoning and its mechanisms in VLMs.}
Recent VLMs have made rapid progress in spatial reasoning on images and videos, including object localization, distance and size estimation, relative direction, and scene-level understanding \citep{vsibench,mmsi,cambrian-s-vsi590k,cambrian-p,spar,osibench,revsi}. Alongside improving model performance, a growing body of work investigates how such reasoning is implemented inside VLMs. One line analyzes how visual information is read or attended, through visual attention, specialized attention heads, or visual cues \citep{adaptvis-attn1,gaze-heads,attention-in-space,scale-adapter,videoanchor}. These studies reveal important functions of the model's visual attention, while others show that attention and answer correctness can also dissociate \citep{aug-attn-obj-only1}. A complementary line probes hidden representations and finds that VLMs encode spatial variables such as scene topology, spatial relations, and object orientation \citep{spatial-feature-space,why-far-looks-up,object-orientations}. However, information being encoded does not necessarily imply that it is used by the generated answer \citep{knowing-isnt-saying,decodable-not-grounded}. \reviclr{\cite{spatial-feature-bg} go beyond decodability, using causal interventions to establish that ordering information distributed into background tokens affects spatial answers. Our regional analysis distinguishes semantic scene structure from queried objects and other regions, quantifying their task-dependent contributions.}

\reviclr{Methods for identifying feature directions also differ in their requirements. Supervised linear probes learn readouts for labeled properties \citep{spatial-feature-bg,object-orientations}; DAS \citep{das-first,das-vlm} optimizes alignments to specified causal variables using interchange targets; and difference-in-means methods \citep{attention-in-space,knowing-isnt-saying} use contrasting example groups. \uprobe{} extracts answer-conditioned directions directly from representations and answer gradients in a training-free and counterfactual-free manner, and traces their utility across semantic scene regions. Using model-generated answer targets also removes the need for ground-truth answer labels during extraction.}



\textbf{Attribution and relevant feature subspaces.} Gradient-based attribution methods relate model internal representations to its outputs \citep{grad-times-input,gradcam,integrated-gradients}, and recent work has adopted such signals to characterize spatial evidence in VLMs \citep{creg}. Most closely related to our mathematical construction, Principal Relevant Component Analysis (PRCA) \citep{prca} identifies low-dimensional activation subspaces that concentrate prediction relevance. \uprobe{} instead derives answer-conditioned feature directions from the first-order effect of feature deletion, validates them by intervention, and traces their causal contributions across semantic regions of the visual scene.


\vspace{-5pt}
\section{\utilityprobe{} and \utilityspace{}}
\vspace{-5pt}
\subsection{Preliminaries and notations}
\label{sec:preliminary}

Vision-language models (VLMs) process image tokens $\mathcal{P}$ from its vision encoder and language tokens $\mathcal{T}$ jointly in a large language model (LLM). Denote $P=|\mathcal{P}|$, $T=|\mathcal{T}|$ for their number. For a token at position $p$ in layer $l$ of the LLM, let $\mathbf{h}^l_p\in\mathbb{R}^d$ denote its feature. The LLM answers the question by generating language tokens. Denote $F$ as the log probability the model assigns to the answer $a=(a_1,\dots,a_T)$, where $F(a)=\sum_{t=1}^{T}\log p\big(a_t\,\big|\,\mathcal{P},\,\mathcal{T},\,a_{<t}\big).$ The answer tokens can either come from the model's own generation $a_{own}$, or from the ground-truth (GT) $a_{gt}$. Accordingly, $F$ can be instantiated as $F_{own}$ and $F_{gt}$. The gradient of $F$ w.r.t. $\mathbf{h}^l_p$ is $\mathbf{g}^l_p=\partial F / \partial \mathbf{h}^l_p \in\mathbb{R}^d.$ The pair $(\mathbf{h}^l_p,\mathbf{g}^l_p)$ is all that \uprobe{} uses; nothing requires training.

\subsection{Procedure of \uprobe{} and definition of \uspace{}}
\label{sec:uspace-uprobe}

\uprobe{} asks which feature directions are actually used by the answer. Two conditions must hold for a direction $\mathbf d$: the token must contain content along $\mathbf d$, measured by $\mathbf d^\top \mathbf h^l_p$, and the answer must be sensitive to perturbations along the same direction, measured by $\mathbf d^\top \mathbf g^l_p$. The product, $(\mathbf d^\top \mathbf h^l_p)(\mathbf d^\top \mathbf g^l_p)=\mathbf d^\top \bigl(\mathbf h^l_p\mathbf g^{l\top}_p\bigr) \mathbf d$, therefore quantifies the coupling between what token $p$ carries and what the answer reads along $\mathbf d$. This motivates the outer product $\mathbf h^l_p\mathbf g^{l\top}_p$, that represents how token content co-occurs with answer sensitivity across all pairs of feature dimensions. Averaging these token-level couplings over image tokens gives the coupling matrix in Eq.~\ref{eq:coupling-matrix}: 
\begin{equation}
    \mathbf{C}^l=\frac{1}{P}\sum_{p\in\mathcal{P}}\mathbf{h}^l_p\,\mathbf{g}^{l\top}_p \in\mathbb{R}^{d\times d}.
    \label{eq:coupling-matrix}
\end{equation} 
We drop the superscript $l$ from here on and will state it when it matters. $\mathbf{C}$ is asymmetric in that its left and right factors play different roles: the left factor represents the content carried by the token, while the right factor represents the direction along which the answer reads that content. To identify the dominant couplings between these two roles, we first consider the singular value decomposition (SVD),
$\mathbf{C}=\sum_i\sigma_i\mathbf{v}_i\mathbf{w}_i^{\top}$, where each singular value $\sigma_i$ measures the strength of the coupling between a content direction $\mathbf{v}_i$ and a read direction $\mathbf{w}_i$. Empirically, the paired directions are nearly orthogonal across VLMs (\supp{}~\ref{app-sec:rank-uspace}), suggesting that neither alone provides a direct causal handle on the answer. To see the reason, consider removing a unit direction $\mathbf{d}$ from every image token, $\mathbf{h}_p\leftarrow\mathbf{h}_p-(\mathbf{d}^{\top}\mathbf{h}_p)\mathbf{d}$.
This intervention changes the answer score to first order by:
\begin{equation}
  \Delta F=-\sum_{p\in\mathcal{P}}(\mathbf{d}^{\top}\mathbf{h}_p)(\mathbf{d}^{\top}\mathbf{g}_p)
  =-P\,\mathbf{d}^{\top}\mathbf{C}\,\mathbf{d},
  \label{eq:quadratic-form-c}
\end{equation}
Therefore, choosing either singular vector as the intervention direction gives
$\mathbf{v}^{\top}(\sigma\mathbf{v}\mathbf{w}^{\top})\mathbf{v}
=\mathbf{w}^{\top}(\sigma\mathbf{v}\mathbf{w}^{\top})\mathbf{w}
=\sigma \mathbf{v}^{\top}\mathbf{w}$, which is approximately 0 given that the paired $\mathbf{v}$ and $\mathbf{w}$ are near-orthogonal. The same holds for the full $\mathbf{C}$, since the singular vectors on each side are orthonormal: $\mathbf{v}_i^{\top}\mathbf{C}\mathbf{v}_i=\mathbf{w}_i^{\top}\mathbf{C}\mathbf{w}_i=\sigma_i\mathbf{v}_i^{\top}\mathbf{w}_i$. To obtain meaningful intervention directions, we note that the quadratic form in Eq.~\ref{eq:quadratic-form-c} depends only on the symmetric part of $\mathbf{C}$:
\begin{equation}
  \Delta F=
  -P\,\mathbf{d}^{\top}\mathbf{C}\,\mathbf{d}=-P\,\mathbf{d}^{\top}\mathbf{S}\,\mathbf{d},
  \qquad \mathbf{S}=\tfrac12\big(\mathbf{C}+\mathbf{C}^{\top}\big),
  \label{eq:quadratic-form-s}
\end{equation}
The eigenvectors of $\mathbf{S}$ are the desired intervention directions. The reason can be seen through the single coupling $\sigma\mathbf{v}\mathbf{w}^{\top}$. For each singular vector pair $(\mathbf{v},\mathbf{w})$, the symmetric part of its rank-one coupling $\sigma\mathbf{v}\mathbf{w}^{\top}$ has one normalized bisector
$\mathbf{b}=(\mathbf{v}+\mathbf{w})/\sqrt{2(1+\mathbf{v}^{\top}\mathbf{w})}$ as an eigenvector, with intervention effect
$\mathbf{b}^{\top}(\sigma\mathbf{v}\mathbf{w}^{\top})\mathbf{b}
=\frac{\sigma}{2}(1+\mathbf{v}^{\top}\mathbf{w})$, a non-zero number even when $\mathbf{v}^{\top}\mathbf{w}\approx0$, given $\sigma>0$. For the full $\mathbf{S}$, the intervention effect along any unit direction $\mathbf{d}$ sums the contributions from all singular vector pairs,
$\mathbf{d}^{\top}\mathbf{S}\mathbf{d}
=\sum_i\sigma_i(\mathbf{d}^{\top}\mathbf{v}_i)(\mathbf{d}^{\top}\mathbf{w}_i)$.
The eigenvectors of $\mathbf{S}$ are exactly the directions that extremize this aggregated effect. Our construction is algebraically related to Principal Relevant Component Analysis (PRCA) \citep{prca}. When PRCA is instantiated with Gradient$\times$Input, its context vector is the output gradient and its symmetrized activation-context matrix coincides, up to a constant factor, with $\mathbf S$ when the expectation is taken over token positions. The distinction is therefore not the eigendecomposition in itself, but the object it is used to characterize. PRCA derives a relevant subspace as a dataset-level decomposition of attribution, whereas \uprobe{} couples image token representations with answer gradients in a VLM inference,
and derives its eigendirections directly from the first-order effect of intervening on the hidden representation. Consequently, \uspace{} is used not only to explain where relevance lies, but as an intervention space whose directions can be removed from or injected into the representation to test necessity and steer the generated answer. 

We define \uspace{} from $\mathbf{S}$. Write
$\mathbf{S}=\sum_j\lambda_j\mathbf{e}_j\mathbf{e}_j^{\top}$ with the positive eigenvalues ordered by
magnitude, $\lambda_1\ge\lambda_2\ge\dots$. The rank-$K$ \uspace{} is:
\begin{equation}
  \mathcal{U}_K=\mathrm{span}\{\mathbf{e}_1,\dots,\mathbf{e}_K\},
  \label{eq:uspace}
\end{equation}
Unlike the two separate singular vector sets of $\mathbf{C}$, \uspace{} provides a single set of feature directions that can be directly removed from or added to token representations, making them explicit causal handles on the model's answer. $\mathcal{U}_K$ overlaps only partially with the principal directions of the token features and with those of the gradients. It is neither the dominant encoding directions nor the leading read directions. At $K=4$, the mean principal-angle cosine is $0.32$ on average across models and samples with the top-$4$ encoding directions, and $0.36$ with the gradient ones. Probing either side alone does not fully recover it.

\textbf{Deriving vision \uspace{} in the language part.} Language tokens read the image tokens through attention, so a language token feature carries vision-derived content, including content that no single image token carries, such as the relation between two objects. To isolate that content approximately, we run the same input once more with the image tokens removed and take the difference, $\Delta\mathbf{h}_t=\mathbf{h}_t-\mathbf{h}_{t,\varnothing}$ for a language token $t\in\mathcal{T}$. The construction of Eq.~(\ref{eq:coupling-matrix})--(\ref{eq:uspace}) then applies unchanged with $(\Delta\mathbf{h}_t,\mathbf{g}_t)$ in place of $(\mathbf{h}_p,\mathbf{g}_p)$, where $\mathbf{g}_t=\partial F/\partial\mathbf{h}_t$, and yields the language-side \uspace{}. This \uspace{} records how the model composes what it has read from vision, which is what a relational answer such as left versus right requires.

\textbf{Token utility}. \uspace{} allows us to quantify how much answer-relevant content each token contributes. For an eigenvector $\mathbf{e}_j$ of $\mathbf{S}$, the token carries content along this direction by $\mathbf{e}_j^{\top}\mathbf{h}_p$, while the answer reads along it by $\mathbf{e}_j^{\top}\mathbf{g}_p$. Their product therefore measures the token's contribution through that utility direction. Summing over the $K$ leading directions defines the per-token \utility{}:
\begin{equation}
  u_p^{K}
  =
  \sum_{j\le K}
  (\mathbf{e}_j^{\top}\mathbf{h}_p)
  (\mathbf{e}_j^{\top}\mathbf{g}_p)
  =
  \mathbf{h}_p^{\top}\mathbf{P}_K\mathbf{g}_p,
  \qquad
  \mathbf{P}_K=\sum_{j\le K}\mathbf{e}_j\mathbf{e}_j^{\top}.
\end{equation}
\Utility{} measures the alignment between what token $p$ carries and what the answer reads within \uspace{}. Note that including all eigenvectors recovers the attribution method $u_p=\mathbf{g}_p^{\top}\mathbf{h}_p$ \citep{grad-times-input,gradcam,prca,creg}. 

We perform \uprobe{} on 5 VLMs with similar size, \qwena{}-9B \citep{qwen35}, \int{}-8B \citep{internvl35}, \qwenb{}-8B \citep{qwen3vl}, \glm{}-9B \citep{glm4v}, \qwenc{}-7B \citep{qwen25vl}. We use two spatial datasets for SFT, VSI590K \citep{cambrian-s-vsi590k} and a video training set that we build from SPAR-7M \citep{spar}. During the SFT, the vision encoder is fixed and all other parameters are trainable. Details about the models and datasets are in \supp{}~\ref{app-sec:exp-detail}.

\vspace{-5pt}
\subsection{Causality of \uspace{}}
\label{sec:uspace-causality}
\vspace{-5pt}
\uspace{} is now a prediction of what the answer depends on. We test the prediction by intervention from two sides: deleting \uspace{} from the image tokens and measuring the answer score tests dependency, and moving the tokens along its axes and reading the generated answer tests steering.

\begin{figure}[t]
  \centering
  \includegraphics[width=0.62\textwidth]{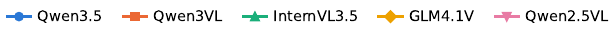}\\[-2pt]
  \begin{subfigure}[b]{0.24\textwidth}
    \centering
    \includegraphics[width=\textwidth]{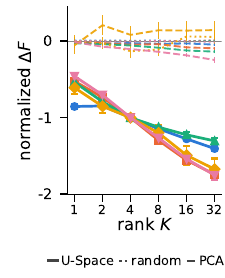}
    \caption{}%
    \vspace{-5pt}
    \label{fig:necessity_a}
  \end{subfigure}\hfill
  \begin{subfigure}[b]{0.24\textwidth}
    \centering
    \includegraphics[width=\textwidth]{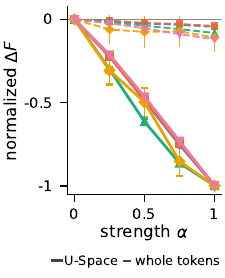}
    \caption{}%
    \vspace{-5pt}
    \label{fig:necessity_b}
  \end{subfigure}\hfill
  \begin{subfigure}[b]{0.24\textwidth}
    \centering
    \includegraphics[width=\textwidth]{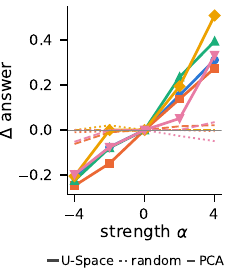}
    \caption{}%
    \vspace{-5pt}
    \label{fig:steering_a}
  \end{subfigure}\hfill
  \begin{subfigure}[b]{0.24\textwidth}
    \centering
    \includegraphics[width=\textwidth]{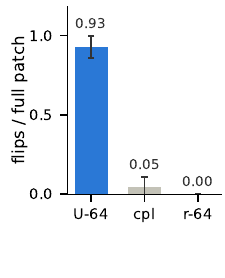}
    \caption{}%
    \vspace{-5pt}
    \label{fig:steering_b}
  \end{subfigure}
  \caption{Causality of \uspace{}: dependency (a, b) and steering (c, d). \textbf{(a)}: The effect of deleting the positive span of the rank-$K$ \uspace{}, the principle components, and random directions. \textbf{(b)}: The effect of removing a fraction $\alpha$ of the rank-$4$ \uspace{} and scaling the tokens. Normalized $\Delta F$: the change of the answer score divided per model by the magnitude of its full $K=4$ deletion. \textbf{(c)}: The output answer change after injecting the \uspace{} features, the principle components, and random directions to image tokens. \textbf{(d)}: Left/right answers that flip when the question tokens are patched by \uspace{} (U-64), its complement (cpl), or a random subspace. \uspace{} carries most of the answer-changing effects. Error bars are standard deviations, over questions in (a, b) and over models in (d).}
  \label{fig:causality}
  \vspace{-15pt}
\end{figure}

\textbf{Dependency.} Recall that $\mathbf{P}_K$ is the projector onto $\mathcal{U}_K$. 
The deletion removes the \uspace{} component of every image token, $\mathbf{h}_p\leftarrow(\mathbf{I}-\mathbf{P}_K)\,\mathbf{h}_p$ for all $p\in\mathcal{P}$. The effect is measured by the change of the answer score, $\Delta F=F_{gt}^{\mathrm{del}}-F_{gt}$ in nats. 
Deleting the negative span simply has the opposite effect, 
We compare the deletion with a random $K$-dimensional subspace $R_K$ and the top-$K$ principal components of the image token features, in mid-to-late layers in each VLM. We randomly choose 50 questions on VSI-bench and report the mean and the standard deviation (SD). Figure~\ref{fig:necessity_a} shows the result. Deleting \uspace{} leads to much larger effects than the other two, indicating that the effect is neither because of a removal of dimensions or variances.

We further show that the dependency result cannot be reproduced by perturbing only the tokens most aligned with \uspace{}. 
Figure~\ref{fig:necessity_b} compares two perturbations. The first removes a fraction $\alpha$ of the top-4 \uspace{} component from every image token, $\mathbf{h}_p\leftarrow\mathbf{h}_p-\alpha\,\mathbf{P}_4\mathbf{h}_p$. The second shrinks whole tokens, $\mathbf{h}_p\leftarrow(1-\beta)\,\mathbf{h}_p$, on the $10\%$ of image tokens with the largest projection onto \uspace{}, with $\beta$ chosen per item so that $\sum_p\|\Delta\mathbf{h}_p\|^2$ matches the first. We put the scaling after any normalization to ensure that the scaling is effective. The answer score falls with $\alpha$ along \uspace{}, whereas the token perturbation of the same budget barely moves it. Therefore, the effect is not explained simply by perturbing a small set of tokens most aligned with \uspace{}. 

\textbf{Steering.} 
Deletion shows that the answer reads \uspace{}; steering asks whether moving the image tokens along its axes moves the generated answer. We choose 50 ``room size" questions, a numeric type of VSI-Bench whose answer is continuous and not dominated by a prior \citep{osibench}. We select the leading axis of the \uspace{} from the ``room size" group, denoted as $\mathbf{u}$. During the forward pass, we add it to all image tokens at one layer: $\mathbf{h}_p\leftarrow\mathbf{h}_p+\alpha\,r\,(\mathbf{u}^\top \mathbf{h}_p) \mathbf{u}$, where $r$ is the root mean square (RMS) of the image token features at that layer. 
$\Delta$ answer in Figure~\ref{fig:steering_a} is the median over the ``room size" samples of the relative change of the generated answer, $(a_\alpha-a_0)/|a_0|$, with $a_0$ the original answer. The generated room size follows $\alpha$ monotonically in every model. 

\reviclr{In Figure~\ref{fig:necessity_a}, \ref{fig:necessity_b}, \ref{fig:steering_a}, we fit \uspace{} separately for each question type using 50 questions on VSI-Bench, and test its effect on held-out  scenes and questions.}

We also investigate the language-side vision \uspace{}, on relational direction questions. We focus on left/right answers and select $60$ scenes, each with a pair of questions that name the same objects but with the opposite order, so that the correct answer flips accordingly. Let $\mathbf{P}^{lang}_K$ be the projector onto the rank-$K$ with $K{=}64$ language-side \uspace{}, fitted on half of the scenes with the same left/right answer. On the other half, we run the first question in the pair and patch its question tokens at one layer with the features of the second, restricted to the subspace, $\mathbf{h}_t\leftarrow\mathbf{h}_t+\mathbf{P}^{lang}_K\,(\mathbf{h}^{swap}_t-\mathbf{h}_t)$ for $t\in\mathcal{T}$, and read the generated answer. The halves are exchanged and two runs are averaged. \reviclr{We do not patch the last prompt token.} We count the flip of the left/right answer after the patching, and divide the number of answer flips by the one from full-feature patching where $\mathbf{P}^{lang}_K=\mathbf{I}$, i.e. the ceiling case. We compare the \uspace{} projection with its complement $\mathbf{I}-\mathbf{P}^{lang}_K$, and a random subspace of the same rank. The results are in Figure~\ref{fig:steering_b}, averaged over 5 VLMs. \uspace{}-based patching steers the answer while the other two cannot. \reviclr{We further control the language patching via fixing the prompt and reflect the frames to reverse the answer, and the results do not change much. See \supp{}~\ref{app-sec:image-reflection-language-uspace}.} We report left/right here because front/back has a strong dataset prior and exhibits a distinct fixed-axis mechanism. See \supp{}~\ref{app-sec:fb-axis}.

\vspace{-5pt}
\subsection{Interpretability of \uspace{} in spatial reasoning}
\label{sec:interpretability}
\begin{figure}
    \centering
    \includegraphics[width=1.0\textwidth,trim={88 330 135 0},clip]{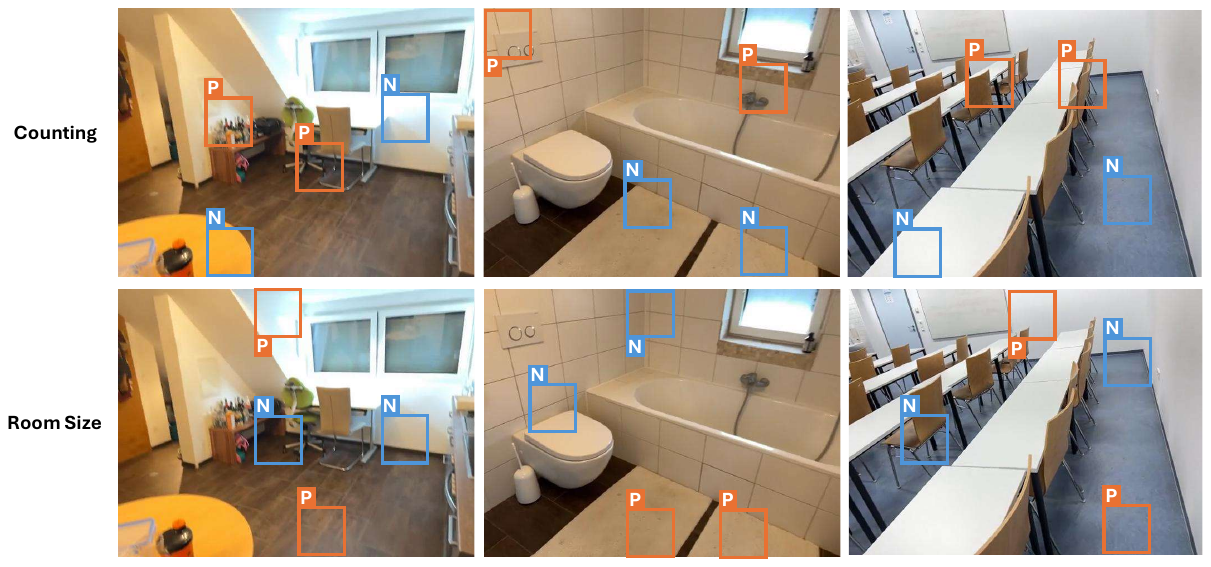}
    \caption{\reviclr{Task-dependent visual patterns associated with the leading U-Space axes. Each column shows the same frame across two question types. \textcolor{orange}{Orange (P)} and \textcolor{customblue}{blue (N)} boxes mark selected patches with large positive and negative projections onto the \uspace{} axis, representing two extrema of the visual concept carried by that axis, e.g. broad surfaces and corners indicate ``area" in ``Room Size", object-related regions and uniform surfaces indicate ``object quantity" in ``Counting". 
    Complete patch visualizations across models and question types are in \supp{}~\ref{app-sec:interpretability}.}}
    \label{fig:interpretability-vis}
    \vspace{-15pt}
\end{figure}

\vspace{-5pt}
\reviclr{We interpret the leading \uspace{} axes through visual examples. For each question type, we average $\mathbf{S}$ over 50 questions and extract the top axis. We rank image tokens by their signed projection onto the axis, which measures the component of each representation along that axis. By comparing patches whose token representations have large positive and negative projections onto each question type’s leading U-Space axis, one can see the contrasting visual patterns associated with that axis. Since an eigenvector is defined only up to sign, we orient the two projections by their observed content for presentation, without changing the selected patches. Figure~\ref{fig:interpretability-vis} shows full-frame examples, with the same frames repeated across two question types. This is to make both the task dependence of the selected regions and their visual context explicit. We use \qwena{} for the full frame demonstration. For ``Counting", object-populated regions contrast with relatively uniform regions, suggesting differences in object numbers. For ``Room Size", extended floor surfaces contrast with corners, suggesting cues about spatial extent. These contrasts provide qualitative interpretations associated with object quantity and area. We also interpret the language-side vision \uspace{} via logit lens \citep{logit-lens}. The logit lens can deliver human-interpretable description of the concepts, e.g. numeral words for ``Counting", ``huge/corner" for ``Room Size", ``distant/gap" for ``Absolute Distance". We refer readers to \supp{}~\ref{app-sec:interpretability} for the details of logit lens experiments and patch visualizations of other VLMs and question types.} 


We note in Figure~\ref{fig:interpretability-vis} and patch visualizations in \supp{}~\ref{app-sec:interpretability} that, across question types and models, many patches highlight walls and floors areas instead of the queried objects, even if few question mentions those areas. Several similar visualizations indicate that the different question types can share the use of similar features. We observe that the top axis in the ``Absolute Distance" and the ``Room Size" has a pair-wise cosine similarity within $[0.58,0.72]$ across 5 VLMs, a quantitative evidence indicating that different spatial questions can depend on similar visual knowledge.

\vspace{-5pt}
\subsection{Cross-dataset consensus of \uspace{}}
\label{sec:cross-dataset-consensus-uspace}
\vspace{-5pt}
We test whether \uspace{} is specific to VSI590K or it generalizes across datasets. We repeat \uprobe{} on the SPAR video set, whose questions come from different templates and sources. We compare the rank-$K$ \uspace{} similarity using principal angle cosines, given by the singular values of $\mathcal{U}^\top_{1,K}\mathcal{U}_{2,K}$. For each question type on VSI, we find its partner type on SPAR by selecting the one with the highest \uspace{} similarity. Between partner types, the \uspace{} similarity is within $[0.68,0.83]$, indicating a cross-dataset consensus of \uspace{}. The partner types are intuitive, e.g., ``relational direction" in VSI finds ``spatial imagination" in SPAR. Details of the results are in \supp{}~\ref{app-sec:consensus}.

\subsection{SFT reorganizes the answer-relevant \uspace{}}
\vspace{-5pt}
\label{sec:sft-creates-uspace}

Our analysis runs on finetuned models, so we ask how their \uspace{} relates to that of the corresponding base models. The rank-4 \uspace{} similarity between the finetuned and base models are within $[0.13,0.45]$ in every question type, indicating large reorganization during SFT while retaining partial overlap. We next ask which part of the coupling accounts for this overlap. We discover that the content direction $\mathbf{v}$ does not change drastically between base and finetuned models, with cosine similarity within $[0.61,0.82]$, while the read one $\mathbf{w}$ rotates drastically to new directions, with cosine similarity within $[0.01,0.29]$. Dominant content directions are much more stable than read directions during SFT, suggesting that SFT primarily reorganizes how existing visual content is read.


\section{Quantifying scene structure’s role in spatial answers}
\subsection{Where are \uspace{} features localized after SFT?}
\label{sec:region-certification}

SFT reorganizes the answer-relevant U-Space, and Section~\ref{sec:interpretability} shows that \uspace{} features highlight non-object areas such as walls and floors. Prior work indicates qualitatively that the wall tokens carry features that matter for spatial reasoning \citep{videoanchor}. \reviclr{Intervention studies further show that ordering information carried by background tokens causally affects spatial answers \citep{spatial-feature-bg}.} \reviclr{We therefore hypothesize that wall and floor regions, which we term \texttt{scene structure}, carry critical answer-relevant utility after spatial SFT. We test this hypothesis by quantifying their utility and intervening on their \uspace{} features.}


\textbf{Definition of scene structure.} On every sampled video frame, we run SAM3 \citep{sam3} with the text \verb|wall| and \verb|floor|, and take the union of the returned masks as the \verb|scene structure|. The objects named in the question are segmented with their names, giving the \verb|queried objects| region. 
An image token belongs to a region when at least half of its patch lies in the region's mask. 
Every token left is assigned to \verb|others|. 
Examples are shown in Figure~\ref{fig:regions_example}. Averaged over scenes, the queried objects occupy roughly $10\%$ of the image tokens, while scene structure and others are of similar size and split the remaining $90\%$ nearly equally.

\newlength{\rowh}
\begin{figure}[t]
  \centering
  \setlength{\rowh}{0.292\textwidth}%
  \begin{subfigure}[c]{0.305\textwidth}
    \centering
    \includegraphics[height=\rowh]{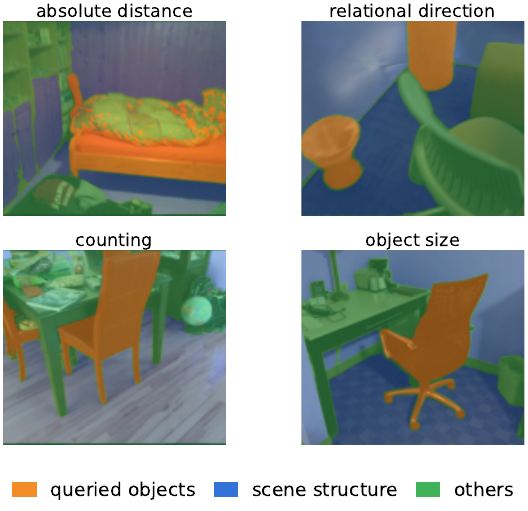}
    \caption{}
    \label{fig:regions_example}
  \end{subfigure}\hfill
  \begin{subfigure}[c]{0.673\textwidth}
    \centering
    \includegraphics[height=\rowh]{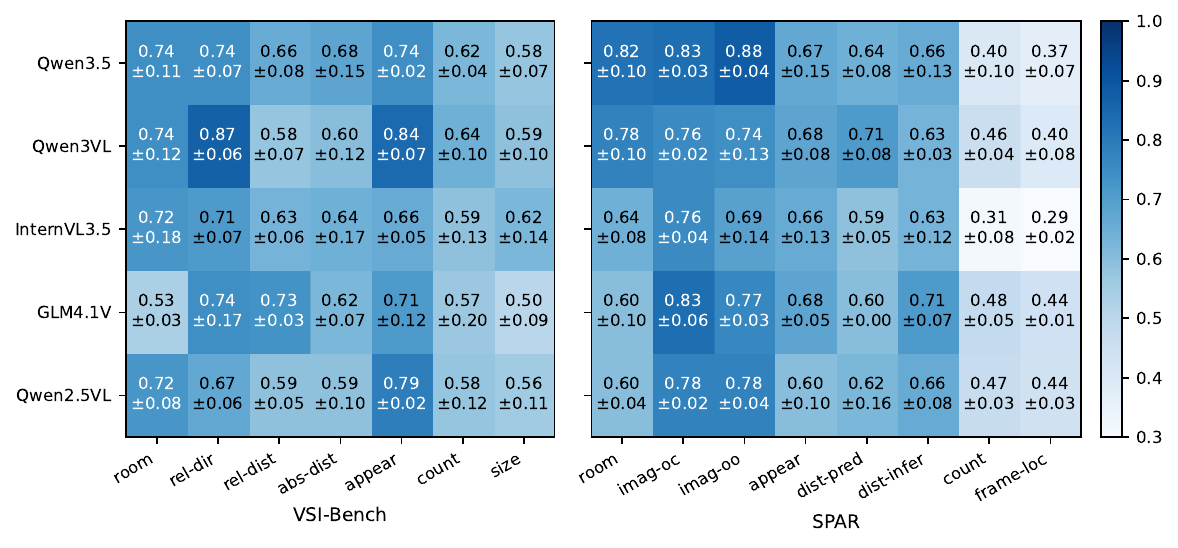}
    \caption{}
    \label{fig:region_certification}
  \end{subfigure}
  \caption{(a) The three regions on one frame of four scenes: the \texttt{queried objects} (\textcolor{customorange}{orange}), the \texttt{scene structure} (\textcolor{customblue}{blue}) and \texttt{others} (\textcolor{limegreen}{green}), from the SAM3 masks. (b) Scene structure is necessary wherever the question needs scene information. Each cell is the fraction of questions of a type on which deleting the type's rank-$4$ \uspace{} on the \texttt{scene structure} tokens lowers the answer score more than the same deletion on a size-matched random token set.}
  \label{fig:region-heatmap}
  \vspace{-15pt}
\end{figure}

\textbf{Comparison of importance between spatial regions.} We test which region of this taxonomy matters for spatial reasoning. We adopt the deletion of Section~\ref{sec:uspace-causality}, removing the rank-$4$ \uspace{} of the question type from the image tokens but restricted to one region, and compare its $\Delta F$ with the $\Delta F$ of the same-size deletion with randomly chosen tokens. A region matters within a question type when its deletion is more damaging than deleting a random set of size-matched tokens, on more than half of the questions. Note that \uspace{} remains the same across regions. We choose the layer to perform \uprobe{} for each model, selecting mid-to-deep layer. We choose three disjoint 30-sample subsets for each question type and report the mean and standard deviation. Results of \verb|scene structure| are in Figure~\ref{fig:region_certification}. \verb|Scene structure| matters in many question types across 5 VLMs. \verb|Queried objects| matters in all question types that involve objects, validating the correctness of our method. The result is in \supp{}~\ref{app-sec:obj-region-certification}. \verb|Others| matters the least across the 5 models, containing irrelevant objects or background. Deleting the tokens themselves, however, cannot make this comparison. Zeroing tokens within a region is no more damaging than zeroing a random token set of the same size. We also compare the importance of \verb|wall| with that of \verb|floor|, and find that they matter roughly equally, with all cells in the damaging heatmap around $0.5$. 

We further calculate the density of the information carried by tokens per region, $\rho_{\Omega}=|\Delta F|/|\Omega|$ where $\Omega$ is one of the three regions and $|\Omega|$ denotes the number of tokens in that region. Per token, the \verb|queried objects| is the densest. The conclusion is therefore not that \verb|scene structure| carries more information per token than objects, but that a region covering $\sim 45\%$ of the tokens, which no question names, carries causally relevant features wherever the question concerns the scene information. Moreover, we can roughly see a taxonomy of the question types. The \verb|scene structure| region matters less in ``count", ``size", ``frame loc" questions than the other ones, where those questions concern more on the object than the scene information.

\subsection{Retaining the use of scene structure predicts better performance}
\label{sec:predictor}
\begin{figure}[t]
  \centering
  \begin{subfigure}[b]{0.64\textwidth}
    \centering
    \includegraphics[width=\textwidth]{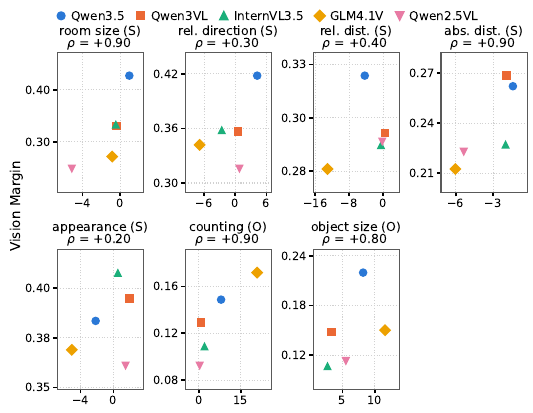}
    \caption{}
    \label{fig:predictor:percat}
  \end{subfigure}\hfill
  \begin{subfigure}[b]{0.34\textwidth}
    \centering
    \includegraphics[width=\textwidth]{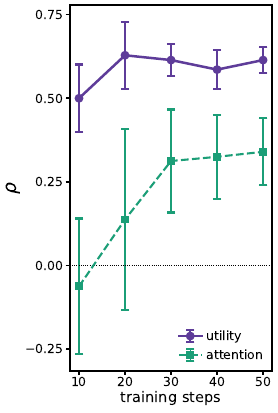}
    \caption{}
    \label{fig:predictor:windows}
  \end{subfigure}
  \caption{The predictor on VSI-Bench. (a) $X$ is the change of the region's fraction of $\sum_p|u_p|$ from the base model to step $20$ of SFT, using the model's own generated answer. The region is scene structure (S) on the five scene types and the queried objects (O) on counting and object size. $Y$ is the vision margin at step $800$ on that type. $\rho$ is the five-model Spearman correlation, on which we do not make any interpretation. (b) The aggregated $\rho$ over all question types at each SFT step. The aggregation is tested under the null hypothesis that model labels are exchangeable, and the \utility{} $p$-values are all under 0.02 while all attention ones are above. \reviclr{Error bar is the standard deviation on three non-overlapping 100-question subsets.}}
  \label{fig:predictor}
  \vspace{-15pt}
\end{figure}

Section~\ref{sec:region-certification} establishes where causally relevant features are localized, not how well a model uses it. Both \verb|queried objects| and \verb|scene structure| regions carry causally relevant features on many question types. We therefore ask: does the regional allocation of utility during SFT track how good it becomes? For a question type and a region $\Omega$, we take the regional fraction of the answer's \utility{} magnitude, $s_\Omega=\sum_{p\in\Omega}|u_p|/\sum_p|u_p|$, averaged over $100$ training questions of the type on VSI590K. Let $X$ be its change from the base model to SFT step $W$. Importantly, $X$ needs no labels. The results are obtained under the model's own generated answer. $Y$ is the vision margin of the model at SFT step $800$ on that type, its accuracy with vision minus its accuracy without. We use vision margin rather than accuracy because \utility{} measures image-derived information, and the margin isolates the accuracy attributable to vision. The 5 VLMs have similar accuracy without images, all within $[43.4,44.0]$. The region selection is fixed in advance by a rule we develop. A scene-demanding type asks about the room or about where things stand in it, so it reads \verb|scene structure|; ``counting" and ``object size" ask for a property of the named objects, so they read the \verb|queried objects|. 
The predictor results are shown in Figure~\ref{fig:predictor}. Under our rule-based assignment of the region reading, the change of the regional utility tends to track the model performance. 
A seemingly counterintuitive phenomenon is that the \verb|scene structure| utility fraction can decrease during SFT. This is because of the compositional nature of $s_\Omega$ and thus the competition between the \verb|queried objects| and \verb|scene structure|, as the model needs to use both for answering spatial questions. Even if in ``room size", the models can lean towards recognizing the objects in the scene, implying a poor performance on estimating the room size. Therefore, it is retaining the usage of \verb|scene structure| that tracks model performance on scene-demanding questions. Note that the \utility{} change in \verb|queried objects| and \verb|others| shows a reverse trend against $Y$ on those scene-demanding questions, as detailed in \supp{}~\ref{app-sec:obj-other-predictor}.

With five models, a single type's rank correlation $\rho$ is coarse, so we do not interpret its value. We aggregate per-type Spearman correlations and assess significance by exact permutation of the five model labels. Details are in \supp{}~\ref{app-sec:statistical-significance}. Utility is significant at every checkpoint with $p \le 0.017$, whereas the attention baseline is not in that $p \ge 0.09$. \reviclr{\Utility{}-based predictor is also better than the attention-based one using a paired statistic; see \supp{}~\ref{app-sec:paired-stats-predictor}.} Attention is a common proxy for where visual information is read, yet it does not fully specify whether the model actually uses the attended content. VLMs can place large attention on tokens that carry nothing \citep{sink,visual-attn-sink-obj-only2}. SPAR shows the same qualitative trend with an additional operation in region assignment. See \supp{}~\ref{app-sec:spar-predictor}. Deleting the contribution from either \verb|wall| or \verb|floor| hurts the predictor performance, indicating both of them contribute to the predictive signal. Training loss disagrees with our predictor and can misplace models, or predicts the model performance without statistical significance, so does training set accuracy, see \supp{}~\ref{app-sec:training-loss-not-predicting}. 

\reviclr{Relative rankings are useful for deciding which candidate models to train further. In our setting, the step-20 \utility{} ranking already identifies \qwena{} as the preferred model, consistent with the 800-step evaluation, which will be detailed later. This supports early model selection, while Appendix~\ref{app:predictor_application} illustrates the application of \utility{} as a warning signal for weak model performance.}

\subsection{Benchmark accuracy}
\label{sec:accuracy}
\begin{table}[t]
  \centering
  \caption{Accuracy (\%) of the five VLMs finetuned on VSI590K for $800$ steps, tested on VSI-Bench. $^\dagger$: The model is finetuned for a full epoch. \textbf{Bold} denotes the best, except the longer-trained \qwena{}.}
  \label{tab:accuracy}
  \small
  \setlength{\tabcolsep}{3.5pt}
  \resizebox{0.8\linewidth}{!}{
  \begin{tabular}{l|c|cccccccc}
    \toprule
    Model & Overall & Room & Abs.\ dist & Rel.\ dist & Rel.\ dir & Appear. & Count & Obj.\ size & Route \\
    \midrule
    \qwena{} & \textbf{71.7} & \textbf{75.2} & \textbf{57.9} & \textbf{73.1} & \textbf{88.5} & 81.9 & \textbf{74.2} & 74.8 & \textbf{48.5} \\
    \qwenb{} & 68.1 & 64.5 & 50.3 & 67.7 & 83.0 & \textbf{84.0} & 72.1 & \textbf{74.9} & 47.9 \\
    \int{}   & 65.1 & 63.4 & 48.6 & 66.5 & 80.3 & 81.6 & 71.7 & 71.1 & 37.6 \\
    \glm{}   & 65.0 & 56.3 & 48.5 & 67.3 & 80.2 & 80.9 & 70.2 & 68.3 & \textbf{48.5} \\
    \qwenc{} & 63.6 & 56.3 & 46.9 & 68.5 & 76.8 & 78.8 & 70.0 & 70.6 & 40.7 \\
    \midrule
    \qwena{}$^\dagger$ & 73.1 & 78.7 & 58.7 & 73.7 & 89.3 & 83.7 & 74.3 & 77.7 & 48.5 \\
    \bottomrule
  \end{tabular}
  }
  \vspace{-15pt}
\end{table}
We perform a 800-step SFT on VSI590K on the 5 VLMs, and evaluate them with RGB-only input on VSI-Bench. Details of the SFT are in \supp{}~\ref{app-sec:exp-detail}. The results are in Table~\ref{tab:accuracy}. The best model, \qwena{}, performs particularly well on scene-demanding questions such as ``room size", ``relational direction", and ``absolute distance". \qwena{} is exactly the model that has the highest mean rank of $X$ in our predictor, and our predictor spots its continuous usage of \verb|scene structure| on those scene-demanding questions in Figure~\ref{fig:predictor:percat}. We thus train \qwena{} to a full epoch, reaching 73.1 overall accuracy on VSI-Bench, a new SOTA on VSI-Bench with only RGB and QA inputs during spatial SFT. See \supp{}~\ref{app-sec:qwen35-sota} for the comparison with previous methods.


\section{Discussions and limitations}
\label{sec:discussion}
\uprobe{} identifies answer-relevant feature directions, but turning this diagnosis into improved accuracy remains open. \uspace{} perturbations move predictions causally, yet neither steering along an axis nor re-weighting attention onto \verb|scene structure| raised benchmark accuracy; see \supp{}~\ref{app:testtime}. Regularizing regional \utility{} during SFT yields no clear gain in our setting, consistent with SFT changing read directions more strongly than content directions inherited from pretraining; see \supp{}~\ref{app:objective}. This suggests several directions for future work. \Utility{} could guide pretraining toward features that preserve scene geometry before task-specific reading is learned. It could also motivate architectures with an explicit pathway for global scene structure, complementing the object-centric representations. As an early diagnostic, regional \utility{} could further guide model, data, or hyperparameter selection before expensive SFT completes. Finally, extending the region taxonomy beyond indoor scenes could reveal the features that support spatial reasoning in open-world environments.

\section{Conclusion}
We introduce \uprobe{}, a training-free method that couples VLM answer gradient with image token features to identify \uspace{}, an answer-relevant feature subspace. Feature interventions provide causal validation. Deleting \uspace{} changes the answer score more strongly than matched controls. Steering along it moves the generated answer. SFT reorganizes \uspace{}, with read directions changing much more than content directions.
Across five VLMs and two video datasets, \uprobe{} reveals that \verb|scene structure| regions, i.e. walls and floors, carry causally relevant features alongside the queried objects. Across the five models, retaining more utility on \verb|scene structure| during early SFT is positively correlated with larger final vision margins on scene-demanding questions, with the correlation visible after just 20 SFT steps. The model ranked the highest by this signal is also the strongest of the five after SFT, reaching 73.1 overall accuracy on VSI-Bench.

\subsection*{AI use statement}


In this work, we used generative AI tools for aiding paper writing and polishing the text. We also used them to write the code and execute the experiments, with human-checked validity and correctness. We have not used generative AI tools to generate synthetic data sets, help develop theoretical models or conceptual frameworks, formulate mathematical claims, provide critical ingredients for proving mathematical claims, assist in the writing of proofs, propose or refine hypotheses, assist with translation, clean and reformat dataset, support qualitative and thematic data analysis, or interpret results. We have reviewed all AI-assisted work. We take responsibility for the final content of this work, including text, claims or artifacts produced with the aid of generative AI.


\subsection*{Ethics statement}

This work investigates existing vision-language models and public spatial-reasoning datasets, and does not involve human subjects or collection of personal data. We do not identify additional ethical concerns specific to this work.


\subsection*{Reproducibility statement}

We provide the training and evaluation details, model checkpoints, dataset information, experiment details in the \supp{}. We will release the code upon acceptance.



\bibliography{iclr2027_conference}
\bibliographystyle{iclr2027_conference}

\appendix

\section{Experiment details}
\label{app-sec:exp-detail}

\subsection{Models and datasets}
Table~\ref{tab:models} lists the five models. All models are obtained from the public checkpoints named in the table. \qwena{} is a hybrid: $24$ of its $32$ layers are linear-attention (Gated DeltaNet) layers and $8$ are softmax-attention layers. We pick the softmax layers for analysis. For all analyses, we select a fixed relative depth across models, using the layer closest to 60\% of the model depth.
\begin{table}[!htbp]
  \centering
  \caption{The five VLMs. Parameters from the checkpoints: total, vision encoder, projector (the merger modules, including \qwenb{}'s DeepStack mergers) and language model.}
  \label{tab:models}
  \resizebox{\linewidth}{!}{
  \begin{tabular}{lccccccc}
    \toprule
    & LM & Vision & \multicolumn{4}{c}{Parameters (B)} & Chosen \\
    Checkpoint & Layers / width & Layers / width & total & vision & proj. & LM & layer \\
    \midrule
    Qwen3.5-9B & 32 / 4096 & 27 / 1152 & 9.41 & 0.42 & 0.04 & 8.95 & 19 \\
    Qwen3-VL-8B-Thinking & 36 / 4096 & 27 / 1152 & 8.77 & 0.42 & 0.16 & 8.19 & 21 \\
    InternVL3.5-8B & 36 / 4096 & 24 / 1024 & 8.53 & 0.30 & 0.03 & 8.19 & 21 \\
    GLM-4.1V-9B-Thinking & 40 / 4096 & 24 / 1536 & 10.29 & 0.71 & 0.19 & 9.40 & 24 \\
    Qwen2.5-VL-7B-Instruct & 28 / 3584 & 32 / 1280 & 8.29 & 0.63 & 0.04 & 7.62 & 17 \\
    \bottomrule
  \end{tabular}
  }
\end{table}

Table~\ref{tab:datasets} lists the datasets. VSI590K \citep{cambrian-s-vsi590k} is the SFT set and VSI-Bench \citep{vsibench} its benchmark. The SPAR video set is built from SPAR-7M \citep{spar} with $32$-frame videos and used both for SFT and, through its validation split, for evaluation. The SPAR training and validation sets share no scene. For the predictor analysis, we pair the training categories in VSI590K and the test ones in VSI-Bench: room size--room size, relative direction (object)--relative direction, relative distance (object)--relative distance, absolute distance--absolute distance, appearance order--appearance order, absolute count--object counting, absolute size (object)--object size.
We sample the frame at 1 fps during training with maximum frame number 64, and test with uniformly sampled 64 frames on VSI, and the maximum and test frame number is 32 on SPAR.
\begin{table}[!htbp]
  \centering
  \caption{Details of the datasets we use.}
  \label{tab:datasets}
  \footnotesize
  \setlength{\tabcolsep}{3pt}
  \begin{tabular}{>{\raggedright\arraybackslash}p{1.5cm}>{\raggedright\arraybackslash}p{2.9cm}>{\raggedright\arraybackslash}p{1.1cm}>{\raggedright\arraybackslash}p{5.4cm}}
    \toprule
    Dataset & Size & Frames & Question types \\
    \midrule
    VSI590K & $590667$ questions & up to $64$ per video &  relative direction (object, camera); relative distance (object, camera); absolute distance; relative size; absolute size; absolute direction; absolute count; relative count;appearance order; room size \\
    \midrule
    VSI-Bench & $5130$ questions videos & $64$ sampled & object size; relational direction; absolute distance; relative distance; appearance order; counting; room size; route planning \\
    \midrule
    SPAR video set & $197540$ training questions; $3200$ validation questions & up to $32$ per video & room size, spatial imagination (object-centric, object-to-object), appearance order, distance prediction, distance inference from a center point, object count, object frame location \\
    \bottomrule
  \end{tabular}
\end{table}

\subsection{Deciding the working layer for \uprobe{}}
\label{app-sec:layer-choice-uprobe}

\begin{figure}[t]
  \centering
  \includegraphics[width=0.62\textwidth]{Figure/causality/fig_legend_models.pdf}\\[2pt]
  \begin{minipage}[t]{0.32\textwidth}
    \centering
    \includegraphics[width=\textwidth]{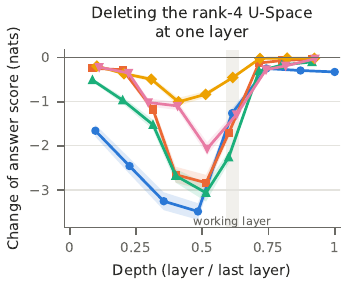}
    \caption{Deleting the rank-4 \uspace{} from the image tokens at one layer. $\Delta F$: mean $\pm$ standard error over 100 questions per model. Shaded band: working layers.}
    \label{fig:layer_deletion}
  \end{minipage}\hfill
  \begin{minipage}[t]{0.32\textwidth}
    \centering
    \includegraphics[width=\textwidth]{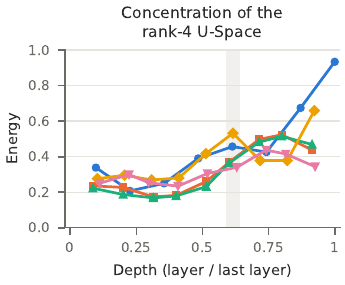}
    \caption{Concentration of \uspace{}: the four largest positive eigenvalues of $\mathbf{S}$ as a fraction of all positive eigenvalues, mean over question types. Shaded band: working layers.}
    \label{fig:layer_concentration}
  \end{minipage}\hfill
  \begin{minipage}[t]{0.32\textwidth}
    \centering
    \includegraphics[width=\textwidth]{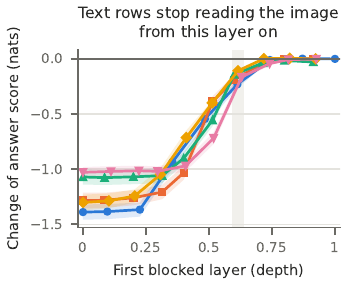}
    \caption{Text tokens stop attending to the image tokens from the given layer on. $\Delta F$: mean $\pm$ standard error over 100 questions per model. Shaded band: working layers.}
    \label{fig:layer_block}
  \end{minipage}
\end{figure}

\begin{figure}
    \centering
    \includegraphics[width=1.0\linewidth]{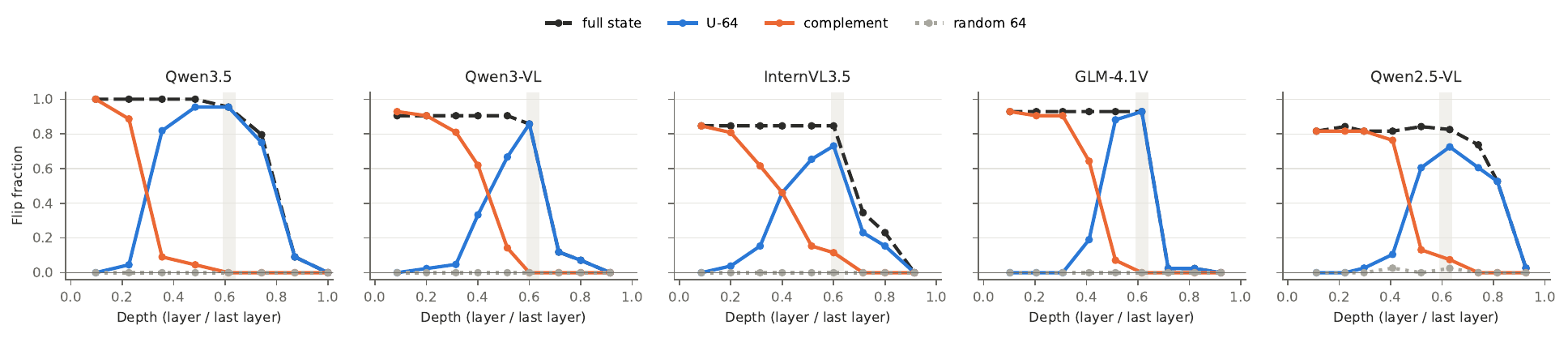}
    \caption{Patch the language-side \uspace{} as in Section~\ref{sec:uspace-causality} at one layer. We do not patch the decision token, i.e., the last prompt token, so the full patch at later layers can also fail because the decision token has finished aggregating information from all previous tokens.}
    \label{fig:layer_patch}
\end{figure}

\reviclr{The layer choice originates from an observation of a tension inside VLMs, that the deletion cost of image-side \uprobe{} and the patching effect of the language-side \uspace{} has a trade off, and at 0.6 depth (the working layer in our experiments) these two effects are both preserved well. The tension is because language tokens need some capacity to organize the vision information distributed among the image tokens to answer the question, and the language tokens themselves need to prepare for the answer after reading the vision information. The former means that in the early layers, there is no low-rank \uspace{} available in the vision and language part to steer the generated answers, so a low-rank language-side patching will not be effective. Moreover, the early layers could suffer from low-deletion effect, potentially due to the used linear approximation in \uprobe{}. The later means that the vision \uspace{} won't have effects on steering the answer because the language tokens stop reading from them. We validate those cases in the 5 VLMs, as shown in Figure~\ref{fig:layer_deletion}, \ref{fig:layer_concentration}, \ref{fig:layer_block}, \ref{fig:layer_patch}. In the early layers, the \uspace{} does not concentrate its energy on the top-axes (Figure~\ref{fig:layer_concentration}) and the language-side patching does not work well (Figure~\ref{fig:layer_patch}); in the later layers, the language tokens can stop reading from the image tokens as blocking the attention from language to image tokens does not change the answer logit much (Figure~\ref{fig:layer_block}), compared with making the model blind and thus a chance-level answer, and the \uspace{} does not have sufficient power to causally affect the answer. Moreover, when the decision row finishes reading the features from the question language tokens, no causal effect could be measured in that case, as shown by the failure of the full patch in Figure~\ref{fig:layer_patch} as we do not patch the decision row token. Together, the close-to-middle 0.6 depth is chosen for every model and used as a heuristic for all involved VLMs, including the Gemma4 model.}

\subsection{Details of SFT}
\label{app:sft}
All models are finetuned with LlamaFactory \citep{llamafactory} with one recipe  in Table~\ref{tab:sft}: the vision encoder is frozen, the projector and the language model are trained. The learning-rate schedule spans one epoch of VSI590K ($2308$ steps at batch $256$), and the models analyzed in the paper are the checkpoints at step $800$, about a third of the epoch. The runs on SPAR use the same recipe with $32$ frames per video, also read at step $800$. We run our all of our experiments on Nvidia GH200 GPUs.

\textbf{Feature resize.} 64 frames at the native resolution of the vision encoders induce huge computational overhead. We resize the frame after the vision encoder. The encoder runs at its native resolution on each frame, and its output feature map is bilinearly interpolated to at most $8\times8$ tokens, keeping the aspect ratio. For \int{}, we resize the frames to $448\times448$ without tiling. The same resize is applied in training and in every evaluation and analysis. 

\textbf{Prompts.} The three thinking models, \qwena{}, \qwenb{} and \glm{}, are finetuned and evaluated with an empty thinking block in the prompt, so they answer directly; \int{} and \qwenc{} use their native chat templates. Evaluation uses VLMEvalKit \citep{vlmevalkit}.
\begin{table}
  \centering
  \caption{SFT configuration.}
  \label{tab:sft}
  \footnotesize
  \begin{tabular}{lp{8.6cm}}
    \toprule
    setting & value \\
    \midrule
    optimizer & AdamW, $\beta=(0.9,0.999)$, weight decay $0$ \\
    learning rate & $5\times10^{-6}$, linear decay to $0$ over one epoch, no warmup \\
    batch & $256$ ($4$ GPUs $\times$ $1$ sample $\times$ $64$ gradient-accumulation steps) \\
    gradient clipping & $1.0$ \\
    image resolution & $147456$ to $262144$ pixels per frame \\
    \bottomrule
  \end{tabular}
\end{table}

\subsection{Comparison with previous methods on VSI-Bench}
\label{app-sec:qwen35-sota}

Table~\ref{tab:vsi_sota} puts the full-epoch \qwena{} of Table~\ref{tab:accuracy} among the VSI-Bench results published for models that take RGB frames at test time, as reported in the respective papers, under the official protocol of \citet{vsibench}: numerical types are scored by mean relative accuracy, relational direction is the mean of its easy, medium and hard subsets, and the average is the mean of the eight task scores. 
Under the task mean, \qwena{} finetuned on VSI590K alone is the best model among those trained from RGB frames and question-answer pairs only; the models above it add camera-pose supervision \citep{cambrian-p}, a feed-forward geometry model on the frames \citep{spacemindpp}, or both a geometry-consistent memory and reinforcement learning with consistency rewards \citep{consispace}, whose SFT model scores $71.2$. 

We can also see that \qwena{} falls behind the most significantly in Absolute Distance category, while it matches or surpasses the current SOTA model in other scene-demanding categories. We note that the answering indoor scene Absolute distance Questions could suffer from a prior, in that the distance between objects are within a small range in indoor scenes \cite{osibench}. For example, answer 1.5m for questions asking about the distance between a sink and a gas stove is nearly always true and can get a high score and low loss during SFT, while the model will be prone to ignoring vision in this case. This category also has the lowest vision margin among those scene-demanding questions, as shown in Figure~\ref{fig:predictor}. We thus assume that \qwena{} has the potential to be SOTA with proper regularization on using the prior information, and advocate for using \qwena{} as the base model for spatial reasoning to ensure a strong baseline.

\begin{table}
  \centering
  \caption{VSI-Bench accuracy (\%) of different VLMs. Ours is the full-epoch \qwena{}. Base: the language or vision-language model the method starts from. Extra: G, a feed-forward geometry model runs on the frames at test time; P, camera-pose supervision during training; D, depth supervision during training; RL, reinforcement learning after SFT. Column order as in Table~\ref{tab:accuracy}. $^{a}$: finetuned on VSI590K only, from Table 1 of \cite{cambrian-p}.}
  \label{tab:vsi_sota}
  \scriptsize
  \setlength{\tabcolsep}{2.5pt}
  \begin{tabular}{llc|c|ccccc|cc|c}
    \toprule
    Method & Base & Extra & Avg. & Room & \begin{tabular}[c]{@{}c@{}}Abs.\\dist\end{tabular} & \begin{tabular}[c]{@{}c@{}}Rel.\\dist\end{tabular} & \begin{tabular}[c]{@{}c@{}}Rel.\\dir\end{tabular} & Appear. & Count & \begin{tabular}[c]{@{}c@{}}Obj.\\size\end{tabular} & Route \\
    \midrule
    Cambrian-S-7B \citep{cambrian-s-vsi590k} & Qwen2.5-7B &  & 67.5 & 72.2 & 50.5 & 71.1 & 76.2 & 80.1 & 73.2 & 74.9 & 41.8 \\
    Cambrian-S-7B$^{a}$ \citep{cambrian-p} & Qwen2.5-7B &  & 69.2 & 74.7 & 53.7 & 71.5 & 82.0 & 84.3 & 73.6 & 75.2 & 38.7 \\
    SenseNova-SI \citep{sensenova-si} & InternVL3-8B &  & 68.8 & 72.8 & 53.5 & 69.6 & 80.8 & 76.4 & 72.0 & 76.8 & 48.5 \\
    \textbf{\qwena{} (ours)}$^{b}$ & Qwen3.5-9B &  & \textbf{73.1} & 78.7 & 58.7 & 73.7 & 89.3 & 83.7 & 74.3 & 77.7 & 48.5 \\
    \midrule
    SpatioLM \citep{spatiolm} & SenseNova-SI & D & 71.6 & 71.5 & 55.7 & 78.2 & 74.4 & 87.8 & 81.9 & 75.2 & 47.9 \\
    Cambrian-P \citep{cambrian-p} & Qwen2.5-7B & P & 73.7 & 76.9 & 60.1 & 74.8 & 89.5 & 85.0 & 74.9 & 76.0 & 52.6 \\
    \midrule
    SpatialStack-5B \citep{spatialstack} & Qwen3.5-4B & G & 67.5 & 68.2 & 55.6 & 67.3 & 84.1 & 83.5 & 71.0 & 69.1 & 41.2 \\
    VLM$^2$-7B \citep{vlm2-memory} & Qwen2-7B & G & 68.8 & 69.9 & 59.6 & 69.0 & 87.8 & 68.3 & 72.5 & 70.8 & 52.6 \\
    SpaceMind \citep{spacemind} & InternVL3-8B & G & 69.6 & 74.2 & 61.4 & 67.2 & 88.4 & 70.6 & 73.3 & 77.3 & 44.3 \\
    GeoThinker \citep{geothinker} & Qwen3-VL-8B & G & 72.6 & -- & -- & -- & -- & -- & -- & -- & -- \\
    SpaceMind++ \citep{spacemindpp} & InternVL3-8B & G & 73.2 & 76.9 & 62.4 & 73.5 & 89.7 & 84.1 & 74.5 & 77.9 & 48.2 \\
    ConsiSpace, SFT \citep{consispace} & Qwen3-VL-8B & G & 71.2 & 71.7 & 73.8 & 68.5 & 83.6 & 73.8 & 71.0 & 77.7 & 49.8 \\
    ConsiSpace, RL \citep{consispace} & Qwen3-VL-8B & G, RL & \textbf{76.6} & 76.3 & 78.9 & 72.1 & 90.1 & 79.9 & 77.9 & 82.2 & 54.7 \\
    \bottomrule
  \end{tabular}
\end{table}

\section{The properties of \uspace{}}
\label{app-sec:rank-uspace}

The symmetric coupling contains positive and negative utility directions. Since our goal is to identify features that support the current answer, we define \uspace{} using the leading positive eigenvalue directions, as in Eq.~\ref{eq:uspace}. Negative eigenvalue directions correspond to features whose removal has the opposite first-order effect.

\begin{figure}
  \centering
  \includegraphics[width=\textwidth]{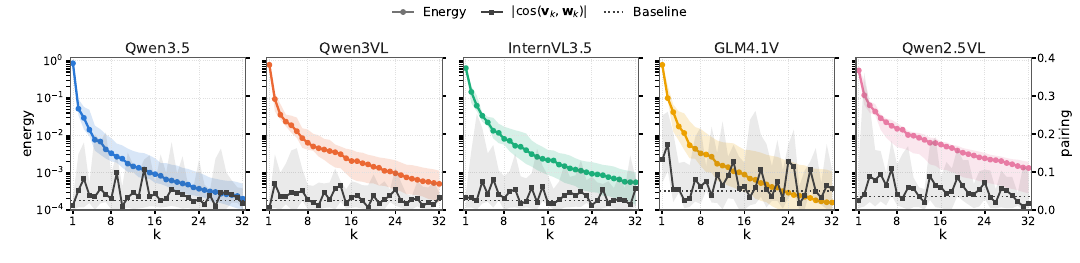}
  \caption{Spectrum of the coupling $\mathbf{C}=\sum_k\sigma_k\mathbf{v}_k\mathbf{w}_k^{\top}$. Solid line is median over the samples and gray band is the range. We also show the energy, $\sigma_k^2/\sum_j\sigma_j^2$, of each pair. The dotted line indicates the expected cosine similarity for two random directions in the model's feature dimension.}
  \label{fig:spectrum}
\end{figure}

Section~\ref{sec:uspace-uprobe} builds \uspace{} from the symmetric part of the coupling $\mathbf{C}$ because the singular directions of $\mathbf{C}$ come in near-orthogonal pairs. Here, we show the per-pair coupling strength of the read and write direction $\mathbf{v}$ and $\mathbf{w}$ in Figure~\ref{fig:spectrum}. We report the median as the solid line as well as the range in the gray area. The content and read directions of every pair are as close to orthogonal as two random directions, i.e. the baseline we show as dotted line.

\subsection{Rank of the \uspace{} in relational direction questions}
\label{app-sec:lang_rank}

In Section~\ref{sec:uspace-causality} we choose $K=64$ for the language-side patching. Here, we show more results by changing $K$, in Table~\ref{tab:lang_rank}. We can see that models can choose to concentrate the information in as few as rank-$16$ \uspace{} such as \qwena{}, while other models can leave the information more distributed. However, all models have nearly full information ready at $K=64$, which is still a low-rank subspace in the $>1000$ dimensionality full feature space in the VLMs.

\begin{table}
  \centering
  \caption{Flip fraction of the language-side subspace patch against the rank $K$ of the \uspace{}.}
  \label{tab:lang_rank}
  \small
  \begin{tabular}{lrrrrrrr}
    \toprule
    model & layer & $K{=}16$ & $K{=}32$ & $K{=}64$ & complement & random & full state \\
    \midrule
    Qwen3.5 & 19 & 0.96 & 0.92 & 0.96 & 0.00 & 0.00 & 0.96  \\
    Qwen3VL & 21 & 0.24 & 0.56 & 0.88 & 0.00 & 0.00 & 0.92  \\
    InternVL3.5 & 21 & 0.00 & 0.44 & 0.78 & 0.08 & 0.00 & 0.86 \\
    GLM4.1V & 24 & 0.65 & 0.83 & 0.91 & 0.00 & 0.00 & 0.93  \\
    Qwen2.5VL & 17 & 0.25 & 0.67 & 0.74 & 0.12 & 0.00 & 0.91 \\
    \bottomrule
  \end{tabular}
\end{table}

\section{Language-side vision \uspace{}}
\label{app-sec:language-side-operator}

\subsection{Language-side vision \uspace{} is necessary for testing answer-dependency}
The experiment with the results in Figure~\ref{fig:steering_b} restricts the partner question's features to the language-side \uspace{}. A vision-side alternative can take two forms. A transplant on the image tokens themselves is empty by construction: the frames precede the question, so under causal attention their states do not depend on it. This does not make the image tokens irrelevant to the answer. The question tokens read them at every later layer, and an injection that adds a direction to them does move answers; it only means that what distinguishes the two partner questions, which objects stand where relative to the anchor, is not in the image tokens. The other form keeps the patch on the question tokens and replaces the subspace. The restriction comes from rank-$64$ \uspace{} of the image tokens rather than the language-side vision residual $\Delta h$.
Table~\ref{tab:visbasis} compares the two subspaces. The vision-side subspace recovers none in \glm{} and $.05$ in \qwena{}, where its complement carries almost the whole effect, $.36$ and $.38$ in \int{} and \qwenb{}, and $.68$ in \qwenc{}. The two spaces overlap only partly, with a mean principal angle cosine $.29$ to $.34$. A language-side operator is thus necessary for composing the vision-side patch-level information in relational questions.
\begin{table}
  \centering
  \caption{Left/right patch of the question tokens with the partner question's features restricted to the rank-$64$ language-side \uspace{} (language) or to the rank-$64$ \uspace{} fitted on the image tokens (vision). We count flip fractions as in Section~\ref{sec:uspace-causality}, and report the mean principal angle cosine between the two rank-$64$ spaces.}
  \label{tab:visbasis}
  \begin{tabular}{lrccc}
    \toprule
    model & layer & lang./full & vision/full & overlap \\
    \midrule
    \qwena{} & 19 & 1.00 & 0.05 & 0.29 \\
    \qwenb{} & 21 & 0.92 & 0.38 & 0.32 \\
    \int{} & 21 & 0.88 & 0.36 & 0.31 \\
    \glm{} & 24 & 1.00 & 0.00 & 0.31 \\
    \qwenc{} & 17 & 0.89 & 0.68 & 0.34 \\
    \bottomrule
  \end{tabular}
\end{table}

\subsection{Control the prompt effect in language-side \uspace{}}
\label{app-sec:image-reflection-language-uspace}

\begin{figure}
    \centering
    \includegraphics[width=0.3\linewidth,trim={0 20 0 0},clip]{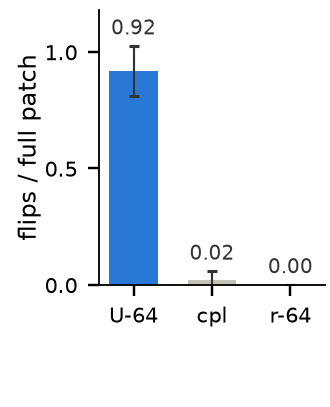}
    \caption{Control the prompt effect in language-side \uspace{} by fixing the prompt while reflecting the input frames. \uspace{} carries answer-relevant vision features in this case.}
    \label{fig:image-reflection-language-uspace}
\end{figure}

\reviclr{In Section~\ref{sec:uspace-causality}, we investigate the causal effect of \uspace{}. Here, we control the effect of the prompt change in this experiment. We fix the prompt while reflecting the input frames so that the ground truth answer reverses accordingly. We pick those QA pairs that the model can answer correctly before or after the reflection, and perform the same experiment as in Section~\ref{sec:uspace-causality}. The results are given in Figure~\ref{fig:image-reflection-language-uspace}, and it follows the conclusion that language-side \uspace{} carries answer-relevant vision features.}

\section{Front/back: the scene-level axis}
\label{app-sec:fb-axis}
The front/back axis of Section~\ref{sec:uspace-causality} is in all five models. However, we find that the front/back answers suffer from a dataset bias. 77\% of front/back answers in VSI590K and 84\% in VSI-Bench are "front", whereas left/right is balanced. The mechanism is therefore different from the left/right one, in that the front/back answer relies on a fixed vision-side axis whose positive end is the ``front" answer. We take $40$ questions from the relative direction questions in VSI-bench, $20$ whose answer involves ``front" and $20$ whose answer contains ``back". We use \uprobe{} on the vision side to get \uspace{}, on 39 of the 40 questions. We inject the top-1 direction of that \uspace{} into the remaining one question's image token features, using the operation in the steering experiment. We find that all injections with a positive steering weight changes the answer towards ``front", while when we repeat the experiment on the left/right case a positive steering weight changes the answer towards what the model has already generated. Intuitively, the axis is fitted on questions balanced between the two answers, so it can only be shared if the model reads the scene alike across questions. For front/back it does: the same feature raises the front score in front-answer and back-answer questions alike, and the shared direction is a push that moves every answer the same way. For left/right it does not: the same wall or object raises the left score under one observer and target and lowers it under another, so the question-specific reads cancel, and what remains can at most sharpen or weaken the decision each question has already made. 

\textbf{Facing reversal.} On the same questions, rewriting ``facing the Y'' as ``facing away from the Y'' turns the observer by $180$ degrees, which negates both components of the correct answer. Note that however, the models are not supposed to be adapted to such an out-of-distribution condition and will collapse towards a prior or random baselines \citep{revsi}. The generated answers collapse to the frontal default in every model, whereas the left/right answers stay divided between the two sides. The front/back component does not follow the stated frame, and the left/right component does not collapse towards a fixed prior.

\subsection{Front/back from the language side}
\label{app-sec:fbpatch}

The left/right patch of Section~\ref{sec:uspace-causality} has a front/back counterpart. We repeat the left/right patching experiment in Section~\ref{sec:uspace-causality} and find that patching U-64 only carries most of the full-feature flips, within a ratio of $[0.78,0.98$ across 5 VLMs. Detailed results are in Table~\ref{tab:fbpatch}. An interesting fact is that a back answer moves to front in all cases under full patching, while a front one moves to a back in only 28\% to 62\% of the cases under full patching. It indicates that the vision-side fixed front prior in Appendix~\ref{app-sec:fb-axis} plays a role during the patching, and the model relies on that dataset prior to answer.

\begin{table}
  \centering
  \caption{Front/back patching for steering. We show the number of questions $n$, and the one that flips under the full-feature patching ``full". We report the flips under U-64, cpl, and r-64 just like in Section~\ref{sec:uspace-causality}, along with the ratios. The last two columns split the count by direction as $n$/full/U-64, where $n$ is the number of the question with the answer on the left of the arrow. They show that all back answers are flipped to front under the patching, while the ``front" answer, suffered from a prior, resists to become ``back" even under the full-feature patching.}
  \label{tab:fbpatch}
  \small
  \begin{tabular}{lrrrcc}
    \toprule
    model & U-64/full & cpl/full & front$\to$back & back$\to$front \\
    \midrule
    \qwena{} & 0.98 & 0.00 & 42/26/25 & 28/28/28 \\
    \qwenb{} & 0.93 & 0.07 & 39/19/17 & 26/26/25 \\
    \int{} & 0.92 & 0.20 & 40/11/9 & 14/14/14 \\
    \glm{} & 0.94 & 0.00 & 41/14/12 & 19/19/19 \\
    \qwenc{} & 0.78 & 0.26 & 42/12/7 & 11/11/11 \\
    \bottomrule
  \end{tabular}
\end{table}

\section{More results of interpretability}
\label{app-sec:interpretability}

We show more visualizations and logit lens results of the interpretability part in Figure~\ref{fig:patches_qwen35}, \ref{fig:patches_qwen3vl}, \ref{fig:patches_internvl}, \ref{fig:patches_glm4v}, \ref{fig:patches_qwen25vl}. An eigenvector is defined only up to its sign, so which end of an axis projects high is arbitrary. We therefore identify the two ends of an axis by what they show. For every axis we take the patches with large positive (P) and negative (N) projection, and we orient the axis by content. The orientation decides on which side a set of patches is drawn, not which patches are selected, and it is the orientation under which the same content recurs across models. We note that many patches lie on the wall or floor area, motivating our experiments on testing that these scene structure areas are important for spatial reasoning. 

We further apply the logit lens \citep{logit-lens} to the leading language-side \uspace{} axis for the same question type. Its two ends provide complementary lexical readouts of related semantic contrasts. The logit lens assumes that the intermediate layer already has similar language features as the output layer, while the real alignment can be only partial \citep{tuned-lens}. Here, we keep our training-free framework. The aim is a human-readable interface on \uspace{}, not a complete lexicalization of it. Figure~\ref{fig:patches_qwen35}, \ref{fig:patches_qwen3vl}, \ref{fig:patches_internvl}, \ref{fig:patches_glm4v}, \ref{fig:patches_qwen25vl} show the results, along with the visualized patches and frames. We translate all logit lens into English so some can be more than one token. The logit lens deliver human-interpretable description of the concepts. 

\begin{table}[p]
  \centering
  \scriptsize
  \renewcommand{\arraystretch}{0.9}

  \captionof{figure}{Patches of the leading \uspace{} axis per VSI-Bench type, \qwena{}.}
  \label{fig:patches_qwen35}
\end{table}

\begin{table}[p]
  \centering
  \scriptsize
  \renewcommand{\arraystretch}{0.9}
  %
  \captionof{figure}{Patches of the leading \uspace{} axis per VSI-Bench type, \qwenb{}.}
  \label{fig:patches_qwen3vl}
\end{table}

\begin{table}[p]
  \centering
  \scriptsize
  \renewcommand{\arraystretch}{0.9}
  %
  \captionof{figure}{Patches of the leading \uspace{} axis per VSI-Bench type, \int{}.}
  \label{fig:patches_internvl}
\end{table}

\begin{table}[p]
  \centering
  \scriptsize
  \renewcommand{\arraystretch}{0.9}
  %
  \captionof{figure}{Patches of the leading \uspace{} axis per VSI-Bench type, \glm{}.}
  \label{fig:patches_glm4v}
\end{table}

\begin{table}[p]
  \centering
  \scriptsize
  \renewcommand{\arraystretch}{0.9}
  %
 \\[1pt]
    \parbox{4.1\dimexpr0.076\textwidth\relax}{\centering None} & \parbox{4.1\dimexpr0.076\textwidth\relax}{\centering on the back } \\[4pt]
  \end{tabular}
  \captionof{figure}{Patches of the leading \uspace{} axis per VSI-Bench type, \qwenc{}.}
  \label{fig:patches_qwen25vl}
\end{table}

\section{Details of cross-dataset consensus of \uspace{}}
\label{app-sec:consensus}

We measure the cross-dataset similarity using principal angle cosines between rank-$K$ \uspace{}s on VSI590K and SPAR. We choose $K=4$ because we find that within-dataset split-half ceiling of the similarity is around $0.6$ on the two datasets, a moderate value. The answer-used features are not the same across questions as different samples require different knowledge in the scene, while they share certain similarity as spatial reasoning needs common scene features. We choose 50 questions for each question type. Changing the samples does not make huge difference in the result. Table~\ref{tab:consensus} gives the results. The \uspace{}s are similar between the two datasets on partner question types.  Different types of questions require different visual knowledge, but a large part of it is shared: the similarity to the non-partner types of the other dataset stays high while being lower than the partner one, in line with Section~\ref{sec:interpretability}.

The \uspace{} is found even where the model fails. VSI590K SFT is known not to transfer to MMSI \citep{mmsi,cambrian-p} and the model behaves at chance-level, yet we still find the \uspace{} on similar question types to be coherent. The difference is that the eigenvalues of $\mathbf{S}$ is 20-times smaller than the one on VSI or SPAR, indicating a lack of the answer-content coupling. 

\begin{table}[t]
  \centering
  \caption{Cross-dataset similarity of rank-$4$ \uspace{}s, measured by principal angles cosine, divided by the split-half ceiling within each dataset. We report mean $\pm$ standard deviation over the five VLMs. The partner is the type with the highest similarity with the VSI type, and non-partner means averaging the similarity over all other question types than the partner. abs-dist, rel-dist: absolute and relative distance; rel-dir: relational direction; dist-pred: distance prediction; spatial imag: spatial imagination; appearance: appearance order.}
  \label{tab:consensus}
  \small
  \begin{tabular}{cccc}
    \toprule
    VSI-Bench type & SPAR partner & partner & non-partner \\
    \midrule
    abs-dist & dist-pred & 0.78 $\pm$ 0.11 & 0.58 $\pm$ 0.05 \\
    rel-dist & dist-infer & 0.79 $\pm$ 0.09 & 0.59 $\pm$ 0.05 \\
    room & room & 0.68 $\pm$ 0.04 & 0.45 $\pm$ 0.02 \\
    rel-dir & spatial imag & 0.72 $\pm$ 0.03 & 0.61 $\pm$ 0.04 \\
    counting & counting & 0.83 $\pm$ 0.11 & 0.54 $\pm$ 0.02 \\
    appearance & appearance & 0.70 $\pm$ 0.08 & 0.53 $\pm$ 0.06 \\
    \bottomrule
  \end{tabular}
  \vspace{-3mm}
\end{table}

\section{Object matters in all object-involved questions}
\label{app-sec:obj-region-certification}

\begin{figure}
    \centering
    \includegraphics[width=1.0\linewidth]{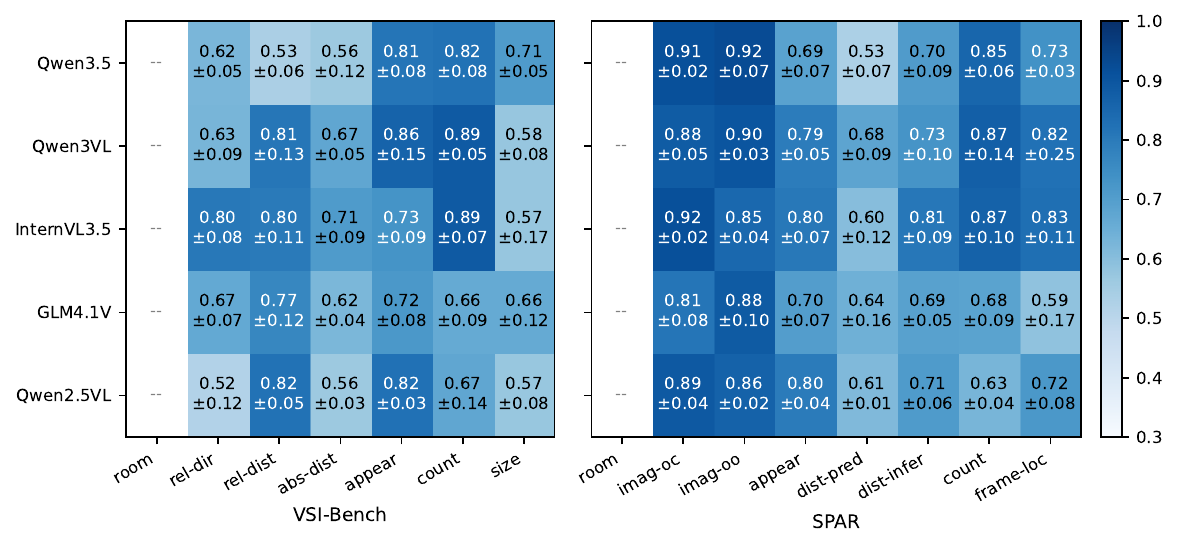}
    \caption{The object in the question is intuitively necessary. Each cell is the fraction of questions of a type on which deleting the type's rank-$4$ \uspace{} on the \texttt{queried objects} tokens lowers the answer score more than the same deletion on a size-matched random token set.}
    \label{fig:region-certification-obj}
\end{figure}

We perform the regional deletion in Section~\ref{sec:region-certification} and claim that \verb|queried objects| region matters in all question types that involve objects. We show the results in Figure~\ref{fig:region-certification-obj}, and they support our claim.

\section{More results of the predictor}
\label{app-sec:predictor}

\subsection{Building the predictor based on object or others region}
\label{app-sec:obj-other-predictor}

\begin{figure}[t]
  \centering
  \begin{subfigure}[b]{0.64\textwidth}
    \centering
    \includegraphics[width=\textwidth]{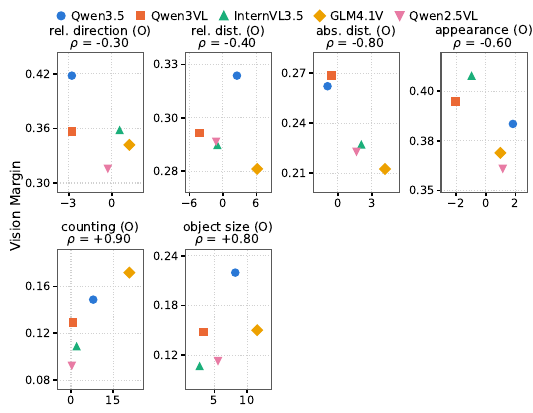}
    \caption{}
    \label{fig:predictor-vsi-object:percat}
  \end{subfigure}\hfill
  \begin{subfigure}[b]{0.34\textwidth}
    \centering
    \includegraphics[width=\textwidth]{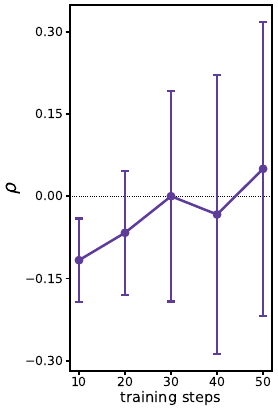}
    \caption{}
    \label{fig:predictor-vsi-object:windows}
  \end{subfigure}
  \caption{The predictor on VSI, with \texttt{queried objects} as the reading region. Note that ``room size" is not applicable in object-based predictor. (a) $X$ is the change of the region's fraction of $\sum_p|u_p|$ from the base model to step $20$ of SFT, using the model's own generated answer. $Y$ is the vision margin at step $800$ on that type. $\rho$ is the five-model Spearman correlation. (b) The aggregated $\rho$ over all question types at each SFT step. The aggregation is tested under the null hypothesis that model labels are exchangeable.}
  \label{fig:predictor-vsi-object}
\end{figure}

\begin{figure}[t]
  \centering
  \begin{subfigure}[b]{0.64\textwidth}
    \centering
    \includegraphics[width=\textwidth]{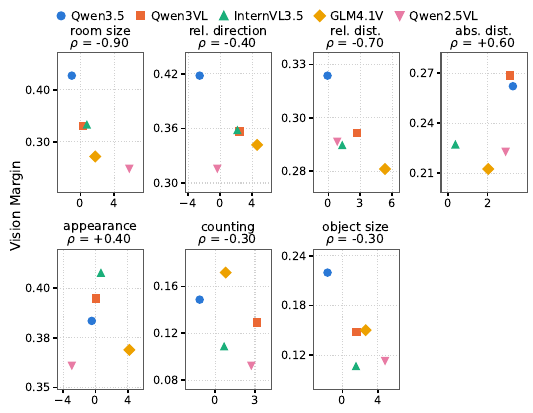}
    \caption{}
    \label{fig:predictor-vsi-other:percat}
  \end{subfigure}\hfill
  \begin{subfigure}[b]{0.34\textwidth}
    \centering
    \includegraphics[width=\textwidth]{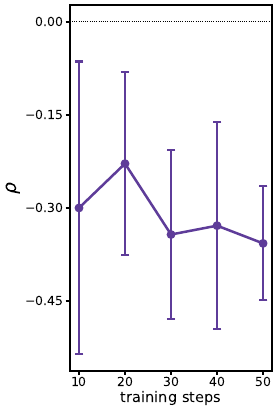}
    \caption{}
    \label{fig:predictor-vsi-other:windows}
  \end{subfigure}
  \caption{The predictor on VSI, with \texttt{others} as the reading region. (a) $X$ is the change of the region's fraction of $\sum_p|u_p|$ from the base model to step $20$ of SFT, using the model's own generated answer. $Y$ is the vision margin at step $800$ on that type. $\rho$ is the five-model Spearman correlation. (b) The aggregated $\rho$ over all question types at each SFT step. The aggregation is tested under the null hypothesis that model labels are exchangeable.}
  \label{fig:predictor-vsi-other}
\end{figure}

We show the results of the per-category \utility{} change on \verb|queried objects| and \verb|others| region, and the corresponding vision margin. The results are shown in Figure~\ref{fig:predictor-vsi-object}, \ref{fig:predictor-vsi-other}. The aggregated correlation is never statistically significant, and \utility{} change in these two regions shows reverse trend against the vision margin on the scene-demanding types, e.g., ``room size", ``relational direction", ``relational distance". We can see an interesting phenomenon that models tend to allocate utility on \verb|others| more, in that its regional utility fraction grows positively. We assume that this is due to the object-centric nature of VLM pretraining, in that a large portion of the data is about object properties and grounding. The \verb|others| region includes exactly natural objects, yet none of them is relevant to the question. However, the model tends to recognize those objects because it costs less energy to focus on them than to focus on plain walls and floors. This interpretation remains a hypothesis and we leave the validation future work. The fact that the \verb|others| region growth and the model performance shows a reverse trend indicates that growth of utility fraction on the \verb|others| region is negatively associated with final vision margin on scene-demanding types. The model might need to refrain from the incentive to attend to object in spatial reasoning but allocate the utility to \verb|scene structure|.

\subsection{Obtaining statistical significance}
\label{app-sec:statistical-significance}

For a SFT step $m$ and a question type $t$, the predictor gives one number per model, $X_{m,t}$, the change of the region's fraction of $\sum_p|u_p|$ from the base model to step $m$, and the outcome gives another, $Y_{m,t}$, the vision margin at step $800$. 
With five models, the per-type Spearman correlation,$\rho_t=\mathrm{Spearman}(X_{\cdot,t},Y_{\cdot,t})$, is highly discrete and unstable so we do not interpret individual $\rho_t$.
The aggregated statistic is the mean over the $T$ types, $\bar\rho=\frac{1}{T}\sum_t\rho_t$, with $T=7$ on VSI-Bench and SPAR. The null hypothesis is that a model's profile of $X$ across the types carries no information about its profile of $Y$, that is, the model labels are exchangeable. Under this null, every one of the $5!=120$ assignments of the five models to the five $Y$ profiles is equally likely, so the reference distribution can be enumerated exactly. For each permutation $\pi$ of the five labels we re-order the $Y$ vectors by $\pi$, the same $\pi$ for every type, recompute every $\rho_t$ and their mean $\bar\rho_\pi$, and report $p=\frac{1}{120}\,\#\{\pi:\bar\rho_\pi\ge\bar\rho\}$, so that $p\ge 1/120=.0083$. This is how we get the floor of $p=0.008$, and $p$-values have an interval of $1/120$. Applying one permutation to every type is what makes the $T$ types a single test rather than $T$ tests. The $T$ can be interpreted as repeated measurements of the same five experimental units, rather than additional experimental units. The types share the same five models so they are not independent replicates.

\subsection{Predictor on SPAR}
\label{app-sec:spar-predictor}

\begin{figure}[t]
  \centering
  \begin{subfigure}[b]{0.64\textwidth}
    \centering
    \includegraphics[width=\textwidth]{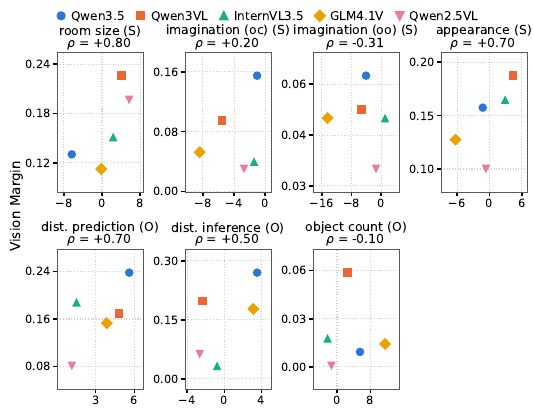}
    \caption{}
    \label{fig:predictor-spar:percat}
  \end{subfigure}\hfill
  \begin{subfigure}[b]{0.34\textwidth}
    \centering
    \includegraphics[width=\textwidth]{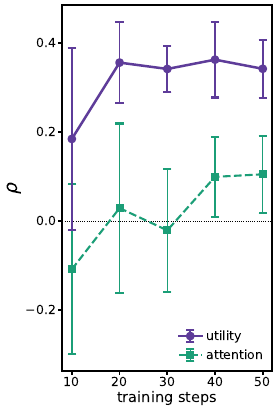}
    \caption{}
    \label{fig:predictor-spar:windows}
  \end{subfigure}
  \caption{The predictor on SPAR. (a) $X$ is the change of the region's fraction of $\sum_p|u_p|$ from the base model to step $20$ of SFT, using the model's own generated answer. The region is scene structure (S) on the scene types and the queried objects (O) on counting, and two question types with explicit object markers (see the text). $Y$ is the vision margin at step $800$ on that type. $\rho$ is the five-model Spearman correlation, on which we do not make any interpretation. (b) The aggregated $\rho$ over all question types at each SFT step. The aggregation is tested under the null hypothesis that model labels are exchangeable.}
  \label{fig:predictor-spar}
\end{figure}

We present the results of the predictor on SPAR, in Figure~\ref{fig:predictor-spar}. We note that the training on SPAR does not work as well as on VSI590K, as the vision margin is low in some categories. We drop the ``frame-loc" as some questions with this type has a ``none" answer, that is no object can be located in the ground truth. We also notice that 54\% answer of the ``counting" type is 2, so this is a prior-contaminated category. Due to the poor training, the predictor performance does not match the one on VSI, yet the trend still holds. The \utility{} predicts after 20 SFT steps with $p$-value in the five points: $0.13,0.05,0.06,0.02,0.02$. The attention-based predictor behaves at chance-level, and no $p$-value is meaningful. We use this predictor result as a support of our claim that spatial reasoning runs on scene structure in scene-demanding questions, instead of delivering another well-performed models after spatial SFT. 

\begin{table}[htbp]
  \centering
  \caption{SPAR validation accuracy at step $800$ (\%). imag: spatial imagination (oc: object-centric, oo: object-to-object); dist-pred: distance prediction; dist-infer: distance inference from a center point.}
  \label{tab:spar_accuracy}
  \begin{tabular}{lcccccccc}
    \toprule
    model & overall & room & imag-oc & imag-oo & appear & dist-pred & dist-infer & count \\
    \midrule
    \qwena{} & 54.2 & 46.1 & 76.5 & 68.2 & 19.0 & 54.7 & 65.0 & 59.2 \\
    \qwenb{} & 53.6 & 55.8 & 71.2 & 66.0 & 24.2 & 51.0 & 57.8 & 59.6 \\
    \int{} & 43.7 & 45.7 & 63.7 & 63.2 & 21.5 & 43.7 & 42.5 & 56.2 \\
    \glm{} & 49.2 & 44.0 & 67.5 & 67.2 & 19.0 & 50.9 & 56.5 & 57.2 \\
    \qwenc{} & 43.7 & 50.5 & 65.2 & 63.7 & 15.0 & 41.4 & 45.8 & 56.5 \\
    \bottomrule
  \end{tabular}
\end{table}

\begin{figure}
    \centering
    \includegraphics[width=1.0\linewidth]{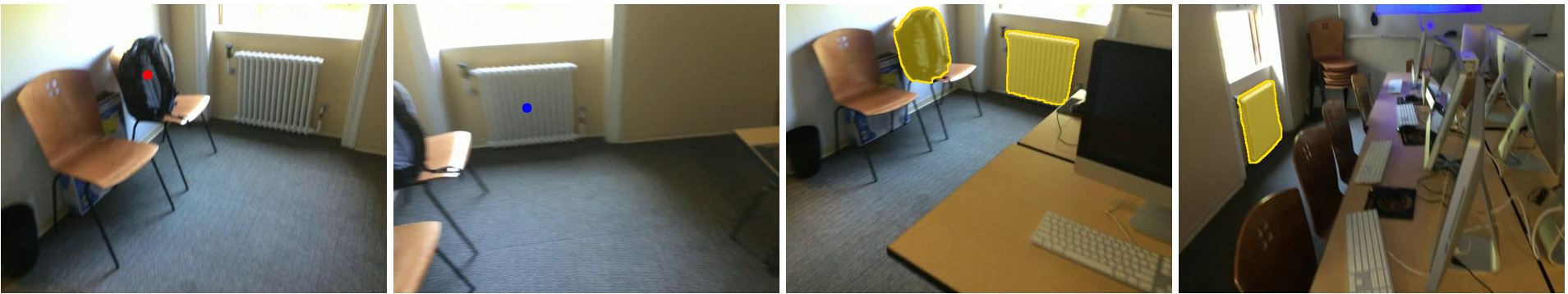}
    \caption{The re-appearance of the objects that are marked out using point markers, in the SPAR video dataset we derived from SPAR-7M.}
    \label{fig:spar-video-reappear}
\end{figure}

\begin{figure}
    \centering
    \includegraphics[width=1.0\linewidth]{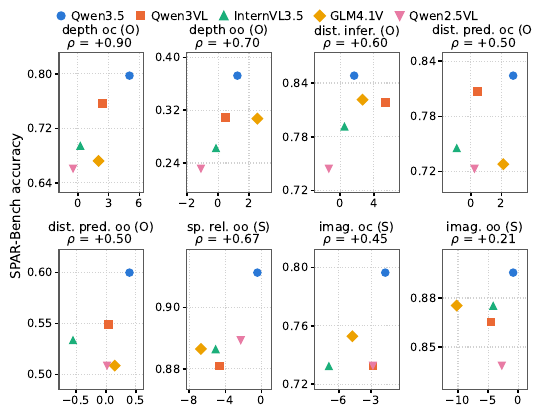}
    \caption{The predictor on SPAR multi-view dataset. Note that this is not the SPAR video set we use in the main paper, but a 2-4 image subset of the SPAR-7m data. It further generalizes the applicability of our predictor onto multi-view dataset beyond video-based data. $X$ is the change of the region's fraction of $\sum_p|u_p|$ from the base model to step $20$ of SFT, using the model's own generated answer. The region is the queried objects (O) on all types with a point marker that marks out the queried objects, and scene structure (S) on the other scene types. $Y$ is the SPAR-bench accuracy at step $800$ on that type. $\rho$ is the five-model Spearman correlation.}
    \label{fig:spar-a-percat}
\end{figure}

Note that we assign two distance inference question types with O, \verb|queried objects|, as the region to be read. This is because we find that in these two categories, although the model indeed needs \verb|scene structure| as shown in Figure~\ref{fig:region-heatmap} in the main paper, the predictor needs to read the object re-appearance of the marked out object in other frames. We show an example in Figure~\ref{fig:spar-video-reappear}.  Our reading is that a point marker covers a few tokens and identifies nothing by itself, so before the model can measure a distance or a depth it has to find the same object in the other frames; the binding of an instance across views replaces the anchoring of a named object to the room that the VSI questions require. To validate, we run our predictor on the multi-view SPAR dataset \citep{spar}, that includes  five point-marker types and three bounding-box types. The point-marker types are depth prediction, object-centric (depth-oc) and object-to-object (depth-oo), distance inference from a center point (dist-infer), and distance prediction, object-centric (dist-pred-oc) and object-to-object (dist-pred-oo); the bounding-box types are object spatial relation, object-to-object (sp-rel-oo), and spatial imagination, object-centric (imag-oc) and object-to-object (imag-oo). All the question types contain ``mv" in the type name, indicating the multi-view property. They are all asking about scene information, yet we assume that the point marker question needs the object re-appearance reading as the performance predictor. We train the 5 VLMs on a subset of SPAR that contains the multi-view questions, using the same setting in Appendix~\ref{app-sec:exp-detail}. We benchmark the trained models on the corresponding question types in SPAR-Bench \citep{spar}. To locate the referent in the frames, we use SAM3 \citep{sam3} prompted with the object names, restricted to the non-marked images. On our video set, where the object re-appears across $32$ frames, we track the object from its marked frame with SAM2 \citep{sam2}. The per-category result is shown in Figure~\ref{fig:spar-a-percat}. Under the rule that point marker types use object re-appearance regions and the other types use \verb|scene structure| as usual, the per-category \utility{} change shows a positive trend with the final performance. Note that, however, the marked object alone does not predict. It is the re-appearance that does the tracking of the performance. This result not only makes our spatial reasoning interpretability more complete, but also proves that our results and conclusion generalize to multi-view datasets, in that \qwena{} achieves the best results on both SPAR datasets, the video one and the multi-view one. 

\begin{figure}
    \centering
    \includegraphics[width=1.0\linewidth]{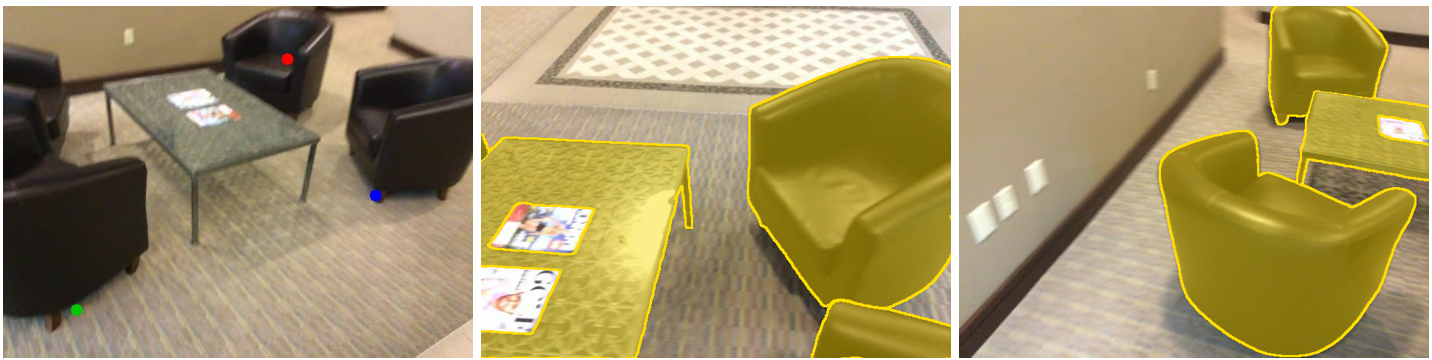}
    \caption{The re-appearance of the objects that are marked out using point markers, in the SPAR multi-view dataset we derived from SPAR-7M.}
    \label{fig:spar-a-reappear}
\end{figure}

\subsection{Training loss disagrees with regional utility change}
\label{app-sec:training-loss-not-predicting}

We test the training cross-entropy loss and find that \qwenc{} achieves good losses during SFT and at step 20 the training loss matches that of \qwenb{}. Our predictor at step 20, in contrast, ranks the \qwenc{} at last. We also test the 7-type aggregated correlation based on training loss and it is not statistically significant, giving $\rho=0.39$ with $p=0.125$ at step 20. We further test the training set accuracy on the data subsets that we use to build the predictor, and it gives $\rho=0.42$ with $p=0.092$. The problem with training set accuracy is that models can collapse to similar training accuracy during SFT but have different final performance. For example, at step 20, the accuracy of all models except \qwena{} on relational direction questions is around 38 to 40. On ``counting", the standard deviation of accuracy across 5 models is just around 0.03. The correlation signal can also differ significantly across subsets. For example, at step 20, the three subsets give 0.61, 0.49 and 0.22. Note that the loss or accuracy change from the base model is not applicable in some models, as the loss can be very large (e.g., 14 in \glm{} at step 0 compared to around 0.5 at step 800) on the thinking models when adapting to the direct output QA format from generating the thinking tokens. For the same reason, the base model accuracy is also suffered from the format or out-of-distribution issue. We highlight that, although obtainable, the training loss and accuracy both need the ground truth labels while our predictor uses label-free, model's generated answer, broadening its application range to scenarios where ground truth is not available at all while one needs to estimate the model performance in spatial understanding. Training set metrics do not necessarily reflect the test performance. They order models more weakly and less stably than our regional-utility-based predictor, which gives statistically significant prediction of the final model performance on held-out data. 

\subsection{Application of the diagnostic predictor to a new model}
\label{app:predictor_application}
The predictor of Section~\ref{sec:predictor} is fitted on five models. We use our conclusion and the predictor to diagnose the SFT of a new model, Gemma4-12B (google/gemma-4-12B-it) \citep{gemma4}. We use the same training recipe as in Appendix~\ref{app-sec:exp-detail}, and record the \utility{} fraction on \verb|scene structure|. We do not perform feature resize, but use the soft token limit specific to Gemma to control the token number. We find that Gemma4 does not use the scene structure during SFT, as shown in Table~\ref{tab:predictor_application}. According to our predictor, Gemma4 is predicted to be the worst model in this case, despite being the largest model. It indeed does not perform well on VSI-Bench, achieving 39.7 overall accuracy. The base model accuracy is 19.7, with refusals to answering questions, e.g., "I cannot provide an estimate of the room's size from these images". The SFT is thus working well, but does not yield a good model at the end. This could either be due to the soft token limitation being too low (we use 70 to match the token budget in other models), the SFT configuration being not suitable, or the Gemma model itself does not have good features for spatial understanding. Whatever the cause, the label-free predictor at places Gemma-4 where its $800$-step accuracy ends, acting as an early diagnostic of the Gemma4 failure on VSI-Bench. 

\reviclr{To compare the Gemma4 directly with the other 5 VLMs used in our experiment, we add it to our predictor analysis, resulting in a 6-model correlation. Adding the model to our correlation calculation changes the step 10 to 50 results to: $0.453 (0.007), 0.673 (0.006), 0.624 (0.003), 0.763 (0.003), 0.771 (0.001)$, suggesting that including Gemma4 strengthens our conclusion.}

\begin{table}
  \centering
  \caption{Change of the \texttt{scene structure} fraction from the base model (mean over the five scene types) and of the object on counting and object size, on the model's own answer, and the vision margin at step $800$. Gemma4 has the largest drop of \texttt{scene structure} fraction, and it is indeed a poor model on VSI-Bench. The predictor successfully acts as an early diagnostic of the Gemma4 failure.}
  \label{tab:predictor_application}
  \small
  \begin{tabular}{llcc}
    \toprule
    Model & step & $\Delta$ structure share (scene) & margin $Y$ (scene) \\
    \midrule
    \qwena{} & 50 & $+0.010$ & $+0.36$ \\
    \qwenb{} & 50 & $+0.006$ & $+0.33$ \\
    \int{} & 50 & $-0.015$ & $+0.32$ \\
    \qwenc{} & 50 & $-0.023$ & $+0.28$ \\
    \glm{} & 50 & $-0.072$ & $+0.26$ \\
    \midrule
    Gemma-4-12B & 10 & $-0.031$ & $+0.05$ \\
    Gemma-4-12B & 20 & $-0.067$ & $+0.05$ \\
    Gemma-4-12B & 30 & $-0.044$ & $+0.05$ \\
    Gemma-4-12B & 40 & $-0.088$ & $+0.05$ \\
    Gemma-4-12B & 50 & $-0.144$ & $+0.05$ \\
    \bottomrule
  \end{tabular}
\end{table}

\subsection{Visualizations of \utility{} change during SFT}

\begin{figure}
    \centering
    \includegraphics[width=1.0\linewidth]{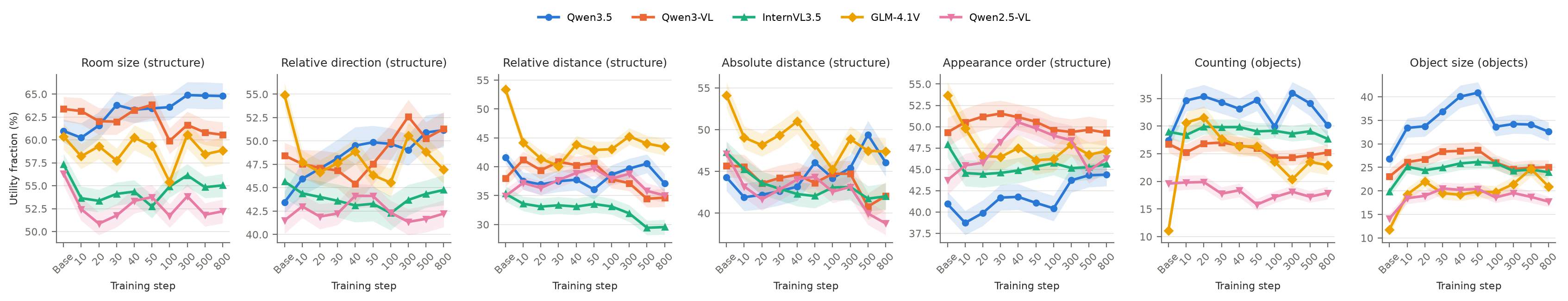}
    \caption{The change of \utility{} fractions during SFT.}
    \label{fig:utility-change}
\end{figure}

\reviclr{We provide the visualizations of \utility{} fraction change in Figure~\ref{fig:utility-change}. Different models have different trends in the utility fraction change, and our predictor utilizes their ranks at each step.}

\section{Test-time interventions based on scene structure}
\label{app:testtime}
Section~\ref{sec:uspace-causality} showed that \uspace{} perturbations move the generated answer. This section records that the two test-time uses of that causal handle we tried do not raise benchmark accuracy.

\textbf{Steering.} We try injecting \uspace{} axes at test time, yet the benchmark accuracy barely changes. The axes in \uspace{} move the answers in the same direction, while a correction of the answer needs a signed move per-question, which is what the model's reading computes. That reading is exactly learned during SFT, while the \uspace{} supplies the feature direction. 

\textbf{Re-weighting attention onto \texttt{scene structure}.} We try multiplying a factor $c$ onto the attention weights of the texttt{scene structure} area, implemented as $+\log c$ on their pre-softmax logits, yet the benchmark accuracy barely changes or can be even worse. This is due to the complex encoding nature of the token features, that a image token is a mixture over appearance, spatial, geometry features. A single routing scalar cannot select what a token carries, and changing the scalar amplifies or attenuates every component at once.

\section{The structure share as a training objective}
\label{app:objective}

\textbf{The objective the predictor suggests.} Section~\ref{sec:predictor} invites a regularizer: the models that keep more of their \utility{} on \verb|scene structure| during finetuning end with larger vision margins, so a term that stops the share from falling should help. We test this on \int{}. For every training question of a scene type (room size, absolute and relative distance, relational direction, appearance order) the loss adds $\lambda\sum_{l\in\{17,26\}}\max(0,\,\bar s_{t,l}-s_l)$ to the cross-entropy, where $s_l=\sum_{p\in\Omega}|u_p|/\sum_p|u_p|$ is the share the predictor reads, with $u_p=\mathbf{h}_p^{\top}\mathbf{g}_p$ of layer $l$ and $\Omega$ on the \verb|scene structure| tokens, and $\bar s_{t,l}$ is the base model's mean share on type $t$; counting and object size carry no term. Only the projector is trained ($34$M parameters; vision encoder and language model frozen), for $100$ steps at batch $256$ from the base model, with $\lambda=2$ and $\lambda=8$. We only train the projector as adding LLM training would not fit the GPU memory as it involves second-order optimization. The term is active on about $60\%$ of the scene questions, yet it does not move its target: on the same questions in the same order, increasing $\lambda$ changes the share by $+.0001$ at layer $17$ and by $+.0002$ at layer $26$. VSI-Bench accuracy is $.5642$ without the term and $.5668$ and $.5675$ with it; on the scene types the per-question difference is $+.005$ ($95\%$ interval $-.002$ to $+.012$) and $+.007$ ($-.001$ to $+.014$), on counting and object size $-.001$. The run without the term stays at the base model's accuracy ($.566$), so $100$ projector steps are a small perturbation of the base model, and we read the run as a test of the term, not of its ceiling. We do not scale it up, for reasons that lie in what the fraction is rather than in these numbers.

\textbf{Why the share is a diagnostic and not an objective.} Our predictor orders base models; it is not an improvement metric within one. The five models are finetuned on the same data, with the same frames and number of steps, and they are already ordered at step $20$ by how much of the \utility{} fraction they keep (Section~\ref{sec:predictor}); the order is therefore largely a property of the models that enter SFT. What the predictor rewards is losing less of the scene structure \utility{}, not gaining it, and nothing in it says that pushing one model's scene structure \utility{} up makes that model better. SFT, moreover, redirects the read and inherits the content (Section~\ref{sec:sft-creates-uspace}). A read can only pick up what the tokens carry, and whether the scene structure tokens carry the extent and the layout of the room in a readable form is, on this evidence, a property of the pretrained model. In our run the term could not move the regional utility through the projector, the one component through which SFT can rewrite that content without retraining the language model. We therefore see the \utility{} as a criterion for the stage at which that content is formed: for choosing a model at the early stage of SFT as a quantity to monitor, or as a guidance to optimize during pretraining, where the features of the scene are learned rather than read.

\section{More ablations, controls, and experiments}

\subsection{Robustness of the predictor to the choice of models}

\reviclr{To test the robustness of our predictor in Section~\ref{sec:predictor} against the choice of models, we perform model leave-one-out experiments. We drop each model and re-calculate the 4-model predictor results, and report the block statistic $\rho$. The floor is now $p=.042$ with a 4-model predictor. The results are given in Table~\ref{tab:predictor_loo}. Our predictor is robust to the choice of models.}

\begin{table}[t]
\centering
\caption{\reviclr{Model leave-one-out of the early-diagnostic predictor on VSI-Bench. Each entry is the block statistic $\rho$, the mean over the seven question types of the Spearman correlation across models between the change of the region's utility share from the base model to step $w$ and the vision margin at step $800$. In parentheses is the p-value. The floor is $p=.042$ in this 4-model leave-one-out experiment.}}
\label{tab:predictor_loo}
\small
\setlength{\tabcolsep}{4pt}
\begin{tabular}{@{}ccccccc@{}}
\toprule
 & All five & \multicolumn{5}{c}{Leaving out} \\
\cmidrule(l){3-7}
Step $w$ & models & Qwen3.5 & Qwen3-VL & InternVL3.5 & GLM-4.1V & Qwen2.5-VL \\
\midrule
10 & $+0.50$ ($0.017$) & $+0.43$ ($0.125$) & $+0.51$ ($0.042$) & $+0.54$ ($0.042$) & $+0.26$ ($0.083$) & $+0.63$ ($0.083$) \\
20 & $+0.63$ ($0.008$) & $+0.57$ ($0.042$) & $+0.63$ ($0.042$) & $+0.66$ ($0.042$) & $+0.46$ ($0.042$) & $+0.74$ ($0.083$) \\
30 & $+0.61$ ($0.008$) & $+0.51$ ($0.042$) & $+0.66$ ($0.042$) & $+0.60$ ($0.042$) & $+0.43$ ($0.042$) & $+0.83$ ($0.042$) \\
40 & $+0.59$ ($0.017$) & $+0.46$ ($0.042$) & $+0.63$ ($0.042$) & $+0.57$ ($0.042$) & $+0.40$ ($0.083$) & $+0.80$ ($0.042$) \\
50 & $+0.61$ ($0.008$) & $+0.54$ ($0.042$) & $+0.66$ ($0.042$) & $+0.60$ ($0.042$) & $+0.43$ ($0.042$) & $+0.80$ ($0.042$) \\
\bottomrule
\end{tabular}
\end{table}

\subsection{Continuous region deletion control}

\reviclr{In Section~\ref{sec:region-certification}, we compare the damaging effect between deleting \uspace{} features from \texttt{scene structure} tokens and a size-matched random control. Here, we provide a further control over the connectivity of the deleted regions. We define a piece of scene structure in a frame as a max group of structure tokens in which any two tokens are connected by a path of steps between tokens adjacent up, down, left or right. Diagonal contact does not count. The size $s$ of a piece is the number of tokens in it. Pieces are found separately in each frame and never join across frames. We find that scene structure regions have 1.96 pieces (std 0.37) on average over 50 scenes. A comparable number occurs on the "others" region, which has 1.99 pieces (std 0.50). The two regions have similar total size, and we then investigate whether they have similar piece size expectations over tokens, i.e, how large a piece a deleted token typically lies in. This is calculated by: (1) Identify pieces $1,...J$ from the visual input; (2) Calculate size of them $s_1,...s_J$; (3) Calculate the expected size of the piece containing a token drawn uniformly from the set, denoted as $\bar{s}$. Such a token lies in piece $j$ with probability $s_j/\sum_{i=1}^{J}s_i$, and thus $\bar{s}=\sum_{j=1}^{J} s_j^2 / \sum_{j=1}^{J} s_j$. The $\bar{s}$ has a median of 23.5 of scene structure and 24.7 of the others region. We therefore use the "others" regions for the continuous region deletion control, as it shares similar connectivity statistics with the scene structure region. We do not prevent the token selection from selecting the tokens belonging to scene structure in order to satisfy the equal-size requirement, but we constrain the selection to not adding the pieces to ensure the connectivity. We perform the same experiments as in Section~\ref{sec:region-certification}, yet we do not observe significant changes of the results. The cell numbers change at most 0.05 with many cells stay the same. This is because many of tokens chosen in our previous control already lie in the "others" region, so the effect is already partially measured. This connectivity control proves that region connectivity does not affect our conclusion.}

\subsection{Paired statistics between \utility{}-based and attention-based predictors}
\label{app-sec:paired-stats-predictor}

\reviclr{We compare the \utility{}-based and attention-based predictors directly with a paired statistic. We adopt two methods to compute the $p$-value. First, we treat model as the experiment unit. We use an exact paired permutation test with models as blocks. Under the null that \utility{} and attention predictor numbers are exchangeable within each model, we enumerate all $2^5$=32 swaps, keeping all question types and subsets of each model together and fixing the $Y$. For each configuration, we recompute the mean difference in Spearman correlations between \utility{} and attention and compute the number that the correlation is larger than the observed one, in absolute value. The floor of this two-sided $p$ is thus $2/32=0.0625$. We recompute the p-values for those observed differences and get: $0.56$ ($0.125$), $0.49$ ($0.0625$), $0.30$ ($0.0625$), $0.26$ ($0.0625$), $0.27$ ($0.0625$). Thus, \utility{} ranks the five models more accurately on average at each checkpoint. The second approach is to treat the question type as the unit. For each step, question type and subset, we compute the Spearman correlation as in Section~\ref{sec:predictor}, separately for utility and attention, and take their difference. We average this difference over the three 100-question subsets and apply a two-sided paired $t$-test across the 7 question types. The mean differences ($p$-values) from step 10 to step 50 are $0.56$ ($0.048$), $0.49$ ($0.012$), $0.30$ ($0.010$), $0.26$ ($0.035$), $0.27$ ($0.028$). The mean difference is also positive on each of the three subsets at all five steps ($0.14$ to $0.67$). We can conclude that the \utility{}-based predictor is quantitatively better than the attention-based one.}

\subsection{\uspace{} features carry local geometry}
\label{app-sec:depth-decoding}

\begin{table}[t]
\centering
\caption{\reviclr{Depth decoding from the image tokens at the \uprobe{}. Within-frame $R^2$ of the teacher's log depth on held-out scenes, only calculated in the \texttt{scene structure} region. Higher is better. 0 is the best constant per frame. Random: a random orthonormal basis of the same rank.}}
\label{tab:depth_decoding}
\small
\begin{tabular}{lcc cc}
\toprule
 & & & \multicolumn{2}{c}{Rank 64} \\
\cmidrule(lr){4-5}
Model & Layer & Full features & U-Space & Random \\
\midrule
Qwen3.5     & 19 & 0.362 & 0.352 & 0.269 \\
Qwen3-VL    & 21 & 0.306 & 0.307 & 0.247 \\
InternVL3.5 & 21 & 0.288 & 0.255 & 0.227 \\
GLM-4.1V    & 24 & 0.249 & 0.200 & 0.217 \\
Qwen2.5-VL  & 17 & 0.174 & 0.169 & 0.159 \\
\bottomrule
\end{tabular}
\end{table}

\reviclr{To test whether the U-Space axes carry geometry information, we decode per-patch depth from them. Targets come from a monocular metric depth estimator (Depth-Anything-V2 Metric Indoor Small \citep{depth-anything-v2}) run on each original full-resolution frame. We take log depth and downsample it to a grid four times finer than the resized feature map. For each model we use 800 VSI590K training questions (100 for each of eight question types). We use 70\% of the data to train the depth decoder and the remaining 30\% for testing, while ensuring that there is no overlap of scenes between train and test. For question type $c$, the U-Space basis $\mathcal{U}_{c,K}$ with $K=64$. The inputs to the depth decoder are: the full value $h_p$, the U-Space features $\mathcal{U}_{c,K}^{\top}h_p$, or $R^{\top}h_p$ on a random orthonormal basis $R$ of the same rank. The decoder has three $3\times3$ convolutions (input to 64 channels, GELU, 64 to 64 channels, GELU, bilinear upsampling by 4, 64 channels to 1). It is trained with the scale-invariant log loss $\overline{d^{2}}-0.85\,\bar{d}^{\,2}$, where $d$ is prediction minus target, using AdamW with learning rate $10^{-3}$, weight decay $10^{-4}$, batch 64. We report the within-frame $R^2=1-\sum_f\sum_{i\in f}(d_i-\bar d_f)^2/\sum_f\sum_{i\in f}(t_i-\bar t_f)^2$ on the test frames, where $t$ is the target and $\bar d_f,\bar t_f$ are frame means. Removing each frame's mean scores relative depth within a frame, so 0 is the best constant per frame. We constrain the test $R^2$ to the \texttt{scene structure} region. Table~\ref{tab:depth_decoding} shows that depth within a frame can be decoded from the \texttt{scene structure} tokens as well as the \uspace{}-projected features, as the \uspace{}-projected features recover most of the depth decoding performance in the full-feature decoding. It can be inferred that depth information is spread across the feature space because a random projection still holds it.}

\end{document}